\documentclass[acmlarge]{acmart}

\AtBeginDocument{%
  }

\setcopyright{acmlicensed}
\copyrightyear{2026}
\acmYear{2026}
\acmDOI{XXXXXXX.XXXXXXX}

\acmJournal{IMWUT}
\acmVolume{0}
\acmNumber{0}
\acmArticle{0}
\acmMonth{11}

\usepackage{subfig}
\usepackage{tikz}
\usepackage{algorithmic}
\usepackage{textcomp}
\usepackage[table]{xcolor}
\usepackage[most]{tcolorbox}
\usepackage{graphicx}
\usepackage{adjustbox}
\usepackage{booktabs}
\usepackage{multirow}
\usepackage{colortbl}
\usepackage{subcaption}
\usepackage{tabularx}
\usepackage{array}
\usepackage{pifont}

\newcommand{\stateyes}{\textcolor{green!65!black}{\ding{51}}}
\newcommand{\stateno}{\textcolor{red!80!black}{\ding{55}}}

\definecolor{BestRed}{HTML}{D7191C}
\definecolor{SecondBlue}{HTML}{2166AC}
\definecolor{ThirdGreen}{HTML}{70AD47}
\definecolor{HighlightPink}{HTML}{F2F2F2}

\newcommand{\ThirdResult}[1]{%
    \textcolor{ThirdGreen}{\textbf{#1}}}

\definecolor{AvgShade}{HTML}{FFFFFF}

\definecolor{AvgOnPink}{HTML}{F2F2F2}

\definecolor{GroupLine}{HTML}{9CA8B5}

\newcommand{\BestResult}[1]{%
    \textcolor{BestRed}{\textbf{#1}}}
\newcommand{\SecondResult}[1]{%
    \textcolor{SecondBlue}{\textbf{#1}}}

\newcolumntype{A}{>{\columncolor{AvgShade}}c}
\newcommand{\GroupDivider}{%
    \color{GroupLine}\vrule width 0.5pt}

\newtcolorbox{questionbox}{
    enhanced,
    colback=gray!5,
    colframe=gray!65,
    boxrule=1.2pt,
    arc=5pt,
    left=7pt,
    right=7pt,
    top=3pt,
    bottom=3pt,
    width=\linewidth
}

\definecolor{myblue}{HTML}{4669C6}
\definecolor{myred}{HTML}{AD171B}
\definecolor{mygreen}{HTML}{92D050}
\definecolor{egocontext}{HTML}{1E6E9B}
\definecolor{egorequest}{HTML}{3A5623}
\definecolor{coopresponse}{HTML}{D18292}

\begin{document}









\title{Tell You What I Need: Planning-Utility-Aware Semantic Evidence Acquisition for Communication-Efficient Cooperative Driving}

\author{Xin Xu}
\authornote{Both authors contributed equally to this research.}
\email{xin.xu@nuaa.edu.cn}

\author{Yanchao Zhao}
\correspondingauthor
\authornotemark[1]
\email{yczhao@nuaa.edu.cn}

\author{Ye Li}

\author{Zhenhan Zhu}
\email{zhuzhenhan@nuaa.edu.cn}

\author{Zhe Zhang}

\affiliation{%
  \institution{Nanjing University of Aeronautics and Astronautics}
  \city{Nanjing}
  \state{Jiangsu}
  \country{China}
}

\author{Lei Xie}
\affiliation{%
  \institution{State Key Laboratory for Novel Software Technology,
  Nanjing University}
  \city{Nanjing}
  \state{Jiangsu}
  \country{China}
}

\renewcommand{\shortauthors}{XXXX et al.}

\begin{abstract}
Connected and autonomous vehicles (CAVs) are emerging as ubiquitous mobile computing platforms, yet blind spots, occlusions, and limited sensing ranges threaten safe trajectory planning. Recent advances in Vehicle-to-Everything (V2X) communication facilitate cooperative driving to mitigate these limitations through information sharing. Nevertheless, existing planning-aware cooperation systems create a potential mismatch between estimated planning relevance and actual planning value, leaving critical planning uncertainties unresolved and posing risks to driving safety. To address this mismatch, we propose Re$^2$CoDrive, a semantic request--response framework that enables planning-utility-aware acquisition of missing planning evidence. Specifically, we first design a Planning-Utility-Aware Gap-Guided Evidence Requester (PAGER) to generate targeted requests by identifying and prioritizing missing evidence based on predicted planning value. Second, we introduce a Request-Aware Visual Evidence Responder (RAVER) to generate reliability-aware responses grounded in collaborators' local observations. Finally, we develop an ego-side fusion module to integrate these responses and refine the initial trajectory. Experiments on the VLA4CoDrive dataset with two multimodal large language models demonstrate 8.0--14.0\% lower average L2 planning error and over 90\% less communication than the strongest cooperative baseline, using about 2.4 KB per planning instance.

\end{abstract}


\ccsdesc[500]{Human-centered computing~Ubiquitous and mobile computing}

\keywords{Cooperative Autonomous Driving, Multimodal Large Language Models, Planning-Utility-Aware Communication, Semantic Request--Response, Trajectory Planning}


\maketitle

\section{Introduction}
\label{se:intro}
Connected and autonomous vehicles (CAVs) are emerging as ubiquitous mobile sensing and computing platforms that integrate onboard perception with wireless communication to support trajectory planning in complex driving environments~\cite{hu2023planning, jiang2023vad, hou2026bevcooper, chitta2022transfuser, chen2024end}. However, safe trajectory planning remains constrained by individual vehicles' limited perception~\cite{xu2023v2v4real, xiang2023hm,liang2025fullperception}, as blind spots and occlusions can obscure critical traffic participants~\cite{liu2026occlusion, song2025don,tao2024enhancing} and lead to unsafe planning decisions~\cite{wang2020v2vnet,zimmer2024tumtraf,hao2024rcooper}. Such safety concerns are particularly relevant to lane changes and merges, with NHTSA estimating an annual average of approximately 503,070 crashes, 188,304 injuries, and 542 fatalities in scenarios potentially addressable by blind spot detection and collision avoidance technologies, based on U.S. crash data from 2011 to 2015~\cite{wang2019target}. This makes mitigating the perceptual limitations of individual CAVs both critical and urgent for safe and reliable trajectory planning in connected driving environments.


Recent advances in vehicle-to-everything (V2X) communication~\cite{zhu2026blindmap,xu2024v2x,hu2022where2comm,huang2025vehicle,yu2022dair} have facilitated cooperative driving, in which CAVs leverage complementary information from surrounding vehicles to mitigate individual perceptual limitations. However, access to complementary information does not necessarily translate into better trajectory planning, as most existing cooperative driving approaches follow a provider-driven \emph{push-and-fuse} paradigm, in which collaborators determine what to share without explicitly considering the ego vehicle's current planning needs. Consequently, the shared information may be perceptually useful but offer limited benefits for refining the ego vehicle's planned trajectory.

\begin{figure}[t]
    \centering
    \includegraphics[width=0.85\columnwidth]{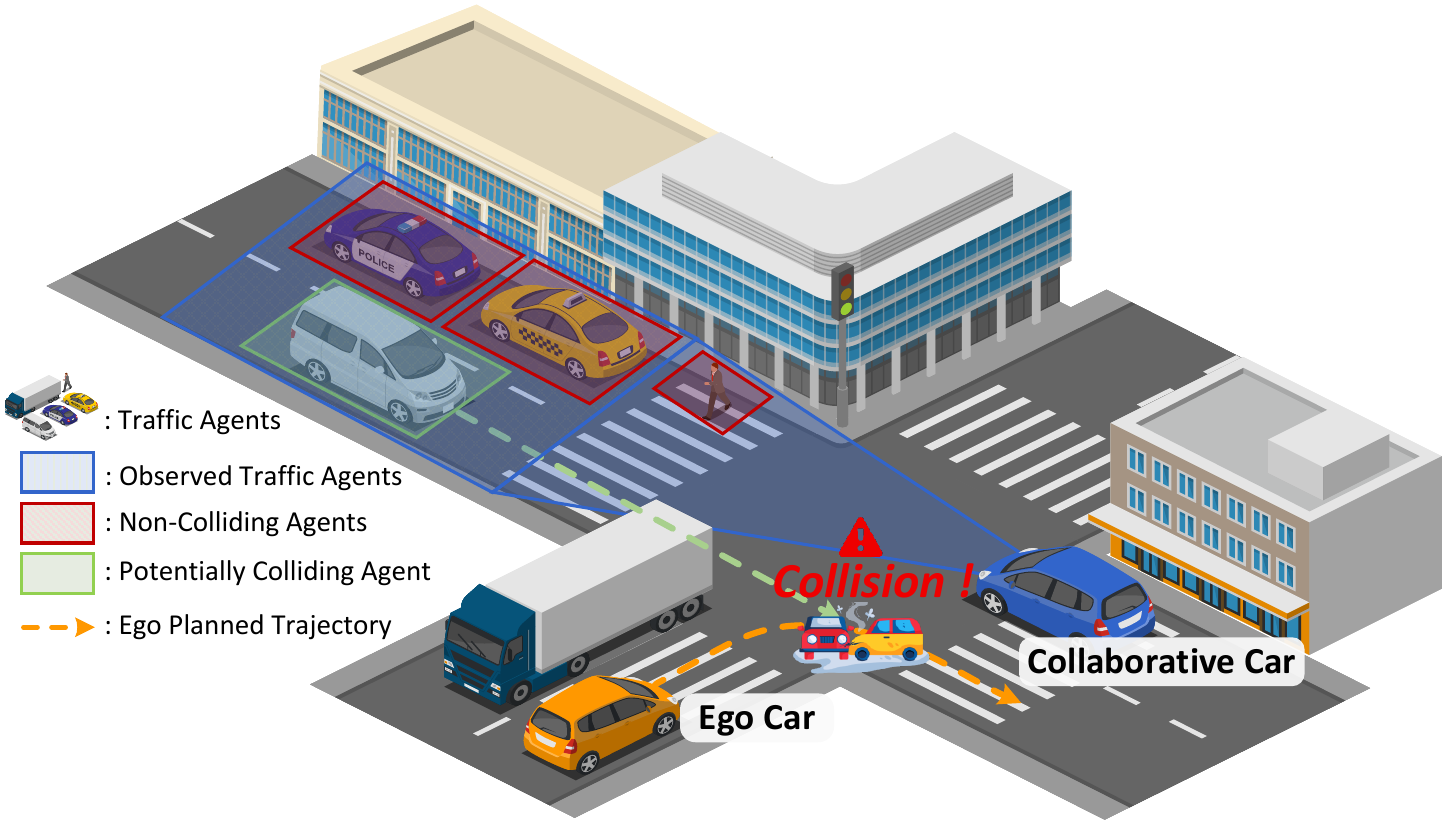}
    \caption{Illustration of the potential mismatch between estimated planning relevance and actual planning value.}
    \label{fig:illustrated}
    \vspace{-4 mm}
\end{figure}

To better align cooperative information sharing with ego vehicle trajectory planning, recent planning-aware approaches have incorporated ego-side planning information to guide the selection of shared information. For example, CoDriving~\cite{liu2025toward} identifies driving-critical regions using planned waypoints and perceptual confidence, whereas Plan2Comm~\cite{xie2024towards} combines candidate trajectories and predicted occupancy to prioritize spatial features for sharing. Although these methods incorporate ego-side planning cues to guide the selection of shared information, they still rely primarily on spatial and perceptual proxies, which may not reliably reflect the actual benefit of the selected information to the ego vehicle's current trajectory planning. As illustrated in Figure~\ref{fig:illustrated}, although multiple nearby traffic agents (\textcolor{myblue}{\textbf{blue region}}) observed by the collaborator may appear spatially relevant (i.e., close to the ego vehicle's planned trajectory) or perceptually uncertain (i.e., poorly perceived by the ego vehicle), some of them (\textcolor{red}{\textbf{red region}}) may not pose a potential conflict with the planned trajectory. By contrast, evidence concerning the agent (\textcolor{mygreen}{\textbf{green region}}) whose future motion may conflict with the ego vehicle's planned trajectory is more directly relevant to resolving its current planning uncertainty. This mismatch between estimated planning relevance and actual planning value is further quantified in Section~\ref{se:motivation_assume}. Consequently, relying on such relevance estimates may divert limited communication resources toward information that provides limited planning benefit, while overlooking critical evidence needed for the ego vehicle's current planning.

This limitation highlights that effective cooperation should go beyond estimating the planning relevance of shared information and explicitly identify the missing evidence that could affect the ego vehicle's current trajectory planning. Specifically, the ego vehicle needs to determine 1) \underline{\textbf{what}} traffic participant or road condition requires verification, 2) \underline{\textbf{where}} the relevant evidence should be sought, and 3) \underline{\textbf{why}} it matters to the current planning decision. These planning needs should then be communicated to collaborators to guide the acquisition of targeted evidence. This motivates a \emph{planning-utility-aware cooperative workflow}, in which the ego vehicle formulates explicit requests based on its missing planning evidence, and collaborators provide corresponding evidence responses. Nevertheless, this workflow raises a key research question:
\begin{questionbox}
\vspace{-1mm}
\textit{How can the ego vehicle explicitly express its planning needs and enable collaborators to generate reliable, request-conditioned evidence responses for collaborative trajectory planning?}
\vspace{-1mm}
\end{questionbox}

\begin{figure}[t]
    \centering
    \includegraphics[width=0.78\columnwidth]{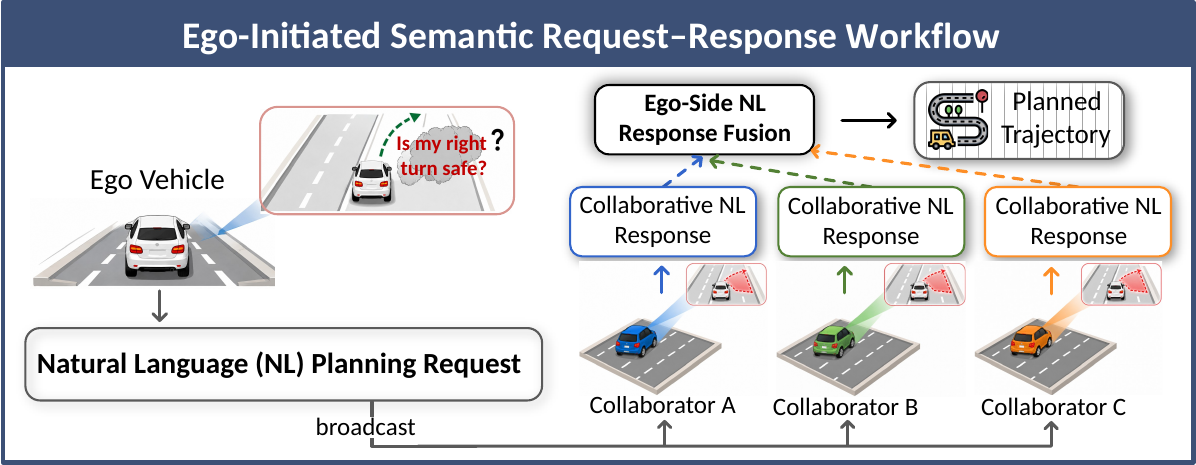}
    \caption{Semantic request--response workflow for cooperative trajectory planning.}
    \label{fig:workflow}
    \vspace{-4 mm}
\end{figure}

With the rapid development of multimodal large language models (MLLMs), their joint visual and language reasoning capabilities offer a promising foundation for addressing this question. As illustrated in Figure~\ref{fig:workflow}, these capabilities enable the semantic request--response workflow in which the ego vehicle expresses its planning needs through compact and semantically explicit natural language (NL) requests, while collaborators ground these requests in their local observations and provide corresponding evidence responses. However, translating this potential into an effective planning-utility-aware cooperative workflow presents two key challenges:

\textcircled{1} \textit{\underline{\textbf{{Challenge 1}}}: How can the ego vehicle identify and prioritize the evidence missing from its current planning decision, and formulate the selected need as a precise request?} 
The ego vehicle must identify the evidence underlying its unresolved planning uncertainty, prioritize candidate gaps according to their potential planning benefit if resolved, and precisely express the selected need in terms of what evidence is required, where it is relevant, and why it matters to the current decision.

\textcircled{2} \textit{\underline{\textbf{{Challenge 2}}}: How can a collaborator reliably ground the ego request in its own observations and return planning-relevant evidence?} 
A reliable response requires request-conditioned reasoning over local temporal observations to determine whether the requested evidence is actually supported. The collaborator must distinguish request-relevant evidence from visually salient but irrelevant content, while avoiding unsupported conclusions when the available observations are insufficient.

To address these challenges, we propose {Re$^{2}$CoDrive}, a semantically grounded request--response framework for cooperative trajectory planning. To address the first challenge, we design the {Planning-Utility-Aware Gap-guided Evidence Requester (PAGER)}, which identifies candidate evidence gaps underlying the ego vehicle's unresolved planning uncertainty, estimates the potential planning benefit of resolving each gap, and selects and realizes the more valuable gap as a precise NL request that explicitly specifies what evidence is needed, where it is relevant, and why it matters to the current planning decision. To address the second challenge, we design the {Request-Aware Visual Evidence Responder (RAVER)}, which grounds the ego request in each collaborator's local temporal observations, determines whether the requested evidence is actually supported, and generates a compact, reliability-aware response containing only request-relevant evidence while avoiding unsupported conclusions when the available observations are insufficient. Finally, an ego-side multimodal fusion module jointly processes the ego planning context, request, and collaborator responses, using prompt-guided evidence arbitration rules to integrate supported evidence while preserving unresolved uncertainty for trajectory refinement. 

We make three key contributions in this paper:

\begin{itemize}
\item \textbf {A key observation of the planning relevance mismatch.}
We identify and quantify a mismatch between estimated planning relevance and actual planning value in cooperative driving. Through counterfactual planning evaluation, we demonstrate that spatial and perceptual relevance may not reliably identify the most beneficial evidence for the ego vehicle's current trajectory planning, motivating a shift toward planning-utility-aware evidence acquisition.

\item \textbf{A planning-utility-aware semantic cooperation framework.}
We propose Re$^{2}$CoDrive, an MLLM-based semantic request--response framework that shifts cooperative information sharing toward ego-initiated, planning-utility-aware acquisition of missing evidence. Specifically, we design the Planning-Utility-Aware Gap-Guided Evidence Requester (PAGER) to identify and prioritize missing planning evidence and formulate contain \emph{What}--\emph{Where}--\emph{Why} requests. Second, we introduce the Request-Aware Visual Evidence Responder (RAVER) to generate request-conditioned, reliability-aware responses grounded in collaborators' local temporal observations. Finally, we develop an Ego-Side Multimodal Fusion module that employs prompt-guided evidence arbitration to integrate these responses for reliable trajectory refinement.

\item \textbf{Extensive Experimental Validation.}
We conduct comprehensive experiments on the VLA4CoDrive benchmark using two MLLM backbones, including baseline comparisons, component ablations, and communication robustness evaluations. Compared with the strongest cooperative baseline, Re$^{2}$CoDrive reduces average L2 planning error by 8.0--14.0\% while transmitting approximately 2.4 KB per planning instance, reducing communication overhead by over 90\%.
\end{itemize}

\section{Related Works}
\subsection{MLLMs for Autonomous Driving}
Recent advances in multimodal large language models (MLLMs)~\cite{caffagni2024revolution, zhang2025cross} have enhanced visual understanding and semantic reasoning for autonomous driving. Existing studies leverage MLLMs to improve driving scene understanding, visual question answering, and interpretable reasoning about traffic interactions~\cite{sima2024drivelm, xu2024drivegpt4,tian2024drivevlm,wang2025embodied, park2025nuplanqa, zhang2025mpdrive}. Other approaches further integrate language-guided reasoning into driving decision-making and end-to-end trajectory planning~\cite{shao2024lmdrive, bae2025social, hallgarten2025routellm, chen2024end}. These advances demonstrate the potential of MLLMs to bridge visual perception, semantic reasoning, and driving decisions. However, most existing MLLM-based approaches primarily rely on observations available to individual vehicles, leaving their decision-making capabilities constrained by limited sensing ranges, blind spots, and occlusions. These limitations motivate cooperative driving frameworks that leverage complementary observations from connected vehicles and roadside infrastructure to support more informed planning decisions.

\subsection{Cooperative Driving in CAVs}
Cooperative driving leverages vehicle-to-everything (V2X) communication to extend the perceptual coverage of individual vehicles. Early studies primarily focus on cooperative perception through exchanging raw observations~\cite{chen2019cooper,han2026colc}, object-level results~\cite{shi2022vips,arnold2020cooperative}, or intermediate features~\cite{chen2019f,wang2020v2vnet,liu2020when2com,hu2022where2comm, zhu2026blindmap}. Raw observation-based methods preserve rich scene information but incur high communication overhead and latency. Object-level methods reduce bandwidth consumption by transmitting detection results, but may discard contextual and uncertainty information useful for downstream planning. Intermediate feature-based methods balance information richness and communication efficiency, yet their latent representations lack explicit semantics and are difficult to interpret. Despite these different representations, most existing approaches emphasize perception-oriented information sharing, which can improve object detection accuracy but does not necessarily yield corresponding improvements in downstream trajectory planning.

To better support downstream planning, recent studies have explored integrating cooperative information directly into ego-vehicle trajectory planning. Coopernaut~\cite{cui2022coopernaut}, UniV2X~\cite{yu2025end}, and UniMM-V2X~\cite{song2026unimm} incorporate multi-agent information into end-to-end driving frameworks. Meanwhile, MLLM-based approaches introduce semantic reasoning into cooperative driving. V2X-VLM~\cite{you2026v2x} integrates multi-view visual observations with textual prompts, V2V-LLM~\cite{chiu2026v2vllm} incorporates perceptual information into language-based cooperative reasoning, and DH-VLM~\cite{song2026dh} explores compact latent representations for cooperative semantic reasoning. Although these methods can improve planning performance, their information exchange generally does not explicitly account for the ego vehicle's specific planning needs. Consequently, the transmitted information may contribute little to the current planning decision while incurring unnecessary communication overhead.

To mitigate this issue, more recent planning-aware approaches incorporate ego-side planning information into information sharing decisions. CoDriving~\cite{liu2025toward} identifies driving critical regions using planned waypoints and perceptual confidence, while Plan2Comm~\cite{xie2024towards} prioritizes feature sharing based on candidate trajectories and predicted occupancy. Nevertheless, these methods still rely primarily on spatial or perceptual cues as indirect proxies for information value, potentially leading to a mismatch between proxy-based relevance and the actual benefit of shared information to the ego vehicle's current trajectory planning. Motivated by this mismatch, we propose Re$^2$CoDrive, an ego-initiated semantic request--response framework that identifies missing planning evidence, prioritizes candidate gaps based on predicted planning value, and enables collaborators to provide targeted responses grounded in their local observations.

\section{Motivation and Preliminary Study}
\label{se:motivation_assume}
To examine whether estimated proxy-based relevance reliably reflects the actual value of cooperative information, we conduct a preliminary study on the relationship between spatial and perceptual relevance and planning benefit. Through counterfactual planning evaluation, we investigate whether proxy-based selection identifies the most valuable evidence, how much planning value is lost when it fails, and whether such mismatches affect downstream trajectory planning.

\subsection{Proxy-Based Relevance vs. Actual Planning Value}
We first examine whether spatial proximity and perceptual visibility can reliably indicate the actual planning value of candidate evidence. To this end, we consider three selection strategies:  \textit{Random}, which selects candidates randomly; \textit{Nearest}, which prioritizes spatially closer candidates; and \textit{Visible}, which favors candidates with higher perceptual visibility. Rather than relying on these selection criteria, we assess the actual planning value of each candidate through counterfactual replanning. Specifically, given the ego vehicle's initial trajectory and planning context, we compare the planning costs before and after incorporating each candidate's evidence to determine its actual planning benefit. This comparison enables us to quantify the mismatch between proxy-based relevance and actual planning value, as formalized below.

\subsection{Counterfactual Evaluation of Planning Value}
\label{se:countfactual_evalution}
To quantify the actual planning value of cooperative information, we adopt a counterfactual evaluation approach that measures how revealing missing evidence affects the ego vehicle's planning outcome. Specifically, let $\mathcal{S}_t$ denote the complete traffic scene at time $t$, and let $\mathbf{X}_t^e=\mathcal{O}_e(\mathcal{S}_t)$ represent the ego vehicle's partial observation, where $\mathcal{O}_e$ denotes its observation process. Due to limited observability, the ego vehicle may lack critical evidence concerning surrounding traffic participants, road conditions, or potential interactions. We represent such candidate evidence gaps as $Z_t=\{z_{t,1},z_{t,2},\ldots,z_{t, K}\}$, where each $z_{t,k}$ denotes a specific piece of information unavailable to the ego vehicle.

To determine which missing evidence is most valuable for planning, we measure its counterfactual effect on the ego vehicle's planned trajectory. Let $\mathbf{T}_t^{0}$ denote the trajectory planned from the ego observation alone, and $\mathbf{T}_{t,k}^{+}$ the trajectory obtained after additionally revealing the ground-truth (GT) evidence associated with $z_{t,k}$. Both trajectories are generated using the same planner but with different available evidence. Given a planning cost function $J(\cdot;\mathcal{S}_t)$, where lower values indicate better planning performance, we define the signed planning benefit as $b_{t,k}^{*}=J(\mathbf{T}_{t}^{0};\mathcal{S}_t)-J(\mathbf{T}_{t,k}^{+};\mathcal{S}_t)$, where both trajectories are evaluated under the same complete-scene conditions. Here, $b_{t,k}^{*}>0$ indicates improved planning, $b_{t,k}^{*}<0$ indicates planning degradation, and $b_{t,k}^{*}=0$ indicates no change in the evaluated planning cost. Accordingly, we define the nonnegative planning value of each candidate as $v_{t,k}^{*}=[b_{t,k}^{*}]_{+}=\max(0,b_{t,k}^{*})$, where $[\cdot]_{+}$ denotes the positive-part operator. Based on these values, we define the planning-optimal evidence selection as
\begin{equation}
\label{eq:planning_optimal_evidence}
k_t^{*}
=
\begin{cases}
\displaystyle
\arg\max_{1\leq k\leq K} v_{t,k}^{*},
& \max_{1\leq k\leq K} v_{t,k}^{*}>0,\\[6pt]
0,
& \max_{1\leq k\leq K} v_{t,k}^{*}=0,
\end{cases}
\end{equation}
where $k_t^{*} = 0 $ denotes the no-request option. Specifically, the oracle selects the evidence with the highest planning value when at least one candidate yields a positive planning benefit. Otherwise, the oracle selects $\varnothing$, indicating that no candidate evidence provides a positive planning benefit under the considered planning objective.

This counterfactual evaluation establishes a planning-value-based GT reference, where the most valuable evidence is identified by its actual contribution to improving the ego vehicle's planning outcome rather than its estimated spatial or perceptual relevance. Complete-scene information is used only for offline counterfactual evaluation and is not available to the ego vehicle during inference. Using this planning-optimal reference, we next investigate whether spatial and perceptual selection criteria can reliably identify the evidence with the greatest planning value.

\subsection{Quantifying the Planning Relevance Mismatch}
\label{mismatch_metric}
Using the planning-optimal evidence $k_t^{*}$ as the GT reference, we quantitatively examine whether spatial and perceptual relevance can reliably reflect actual planning value. We compare three heuristic selection strategies, namely random, nearest-object, and visibility-based selection, against the planning-optimal oracle. These heuristics represent simplified spatial and perceptual selection criteria rather than complete implementations of existing planning-aware methods. We evaluate their effectiveness from three complementary perspectives: \textcircled{1} evidence selection accuracy, measured by Top-1 Evidence Match; \textcircled{2} lost planning value, measured by Normalized Planning Regret; and \textcircled{3} downstream average planning impact, measured by Signed Planning Benefit.

\subsubsection{Experimental Setup.} We conduct a study on the validation split of VLA4CoDrive~\cite{boroujeni2026vla4codrive} using a fixed Qwen3-VL-4B-Instruct-based~\cite{bai2025qwen3} fusion planner, collecting 17,400 candidate vehicle observations across 1,579 planning instances. For each candidate, we provide the planner with a single-object message containing its category and ego-relative position, and assess the resulting 2-s trajectory against the no-message baseline. The planning cost $J$ combines average displacement error (ADE) and a collision penalty. Under a single-message budget, \textit{Random} uniformly selects a candidate, \textit{Nearest} selects the closest object to the ego, \textit{Visible} selects the candidate with the highest visibility score based on apparent object size, occlusion level, and distance to the collaborating camera, while \textit{Oracle} selects the evidence with the highest planning benefit. A higher Top-1 Evidence Match indicates more accurate evidence selection, a lower Normalized Planning Regret indicates less lost planning value, and a higher Signed Planning Benefit indicates greater planning improvement, with negative values indicating degradation.

\begin{figure*}[t]
    \centering
    \subfloat[Top-1 Evidence Match]{
        \includegraphics[width=0.30\textwidth]{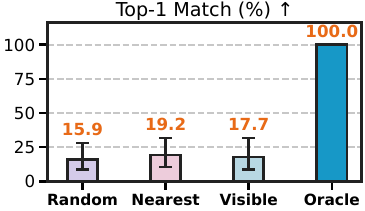}
        \label{fig:illustrated_a}
    }
    \hspace{0.01\textwidth}
    \subfloat[Normalized Planning Regret]{
        \includegraphics[width=0.30\textwidth]{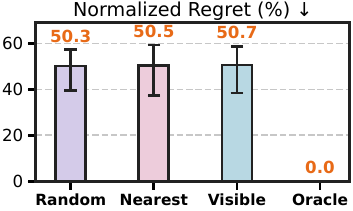}
        \label{fig:illustrated_b}
    }
    \hspace{0.01\textwidth}
    \subfloat[Signed Planning Benefit]{
        \includegraphics[width=0.30\textwidth]{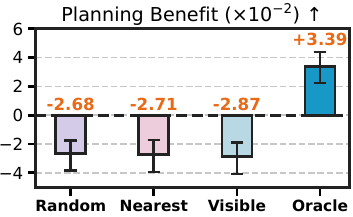}
        \label{fig:illustrated_c}
    }

    \caption{
    Quantitative evaluation of the mismatch between estimated planning relevance and actual planning value.} 
    \label{fig:illustrated_quant}
    \vspace{-4 mm}
\end{figure*}

\subsubsection{Observation 1: Can Proxy-Based Relevance Identify the Most Valuable Evidence?}
We first evaluate whether spatial and perceptual cues can identify the evidence with the highest planning value. As shown in Figure~\ref{fig:illustrated_quant}\subref{fig:illustrated_a}, Nearest and Visible achieve Top-1 Match rates of only $19.2\%$ and $17.7\%$, respectively, close to Random ($15.9\%$). These results suggest that spatial proximity and perceptual visibility are unreliable proxies for actual planning value.

\subsubsection{Observation 2: How Much Planning Value Is Lost Due to Evidence Mismatch?}
We further quantify the planning-value loss caused by surrogate selection. As shown in Figure~\ref{fig:illustrated_quant}\subref{fig:illustrated_b}, Random, Nearest, and Visible incur approximately $50\%$ normalized planning regret, compared with zero for Oracle. This indicates that relevance-based selection may overlook evidence offering substantially greater planning benefits.

\subsubsection{Observation 3: Does Evidence Mismatch Affect Downstream Planning?} 
Finally, we examine the impact of evidence selection on downstream trajectory planning. As shown in Figure~\ref{fig:illustrated_quant}\subref{fig:illustrated_c}, averaged over all 1,579 planning instances, Random, Nearest, and Visible yield negative mean signed planning benefits of $-2.68$, $-2.71$, and $-2.87$ ($\times 10^{-2}$), respectively, whereas Oracle achieves a positive mean benefit of $3.39\times10^{-2}$. These results suggest that proxy-based information selection may degrade planning performance, while oracle selection based on actual planning value can yield more favorable outcomes under the same evaluation setting.

\subsection{Design Insight}
The above analysis and empirical results reveal a fundamental limitation of proxy-based planning relevance estimation: information selected based on spatial or perceptual relevance does not necessarily provide the greatest value to the ego vehicle's current planning decision. Although such cues can guide information selection, they cannot reliably determine which missing evidence would most effectively resolve the uncertainties affecting the ego vehicle's current plan.

This observation motivates a shift from relevance-based information selection toward explicit planning-utility-aware cooperation. Rather than merely indicating which perceptual information should be prioritized, the ego vehicle should identify and communicate its unresolved planning needs, specifying what evidence needs to be verified, where it is relevant, and why it may influence the current planning decision. By explicitly conveying these needs, the ego vehicle enables collaborators to examine their local observations with respect to the requested evidence, rather than relying solely on predefined relevance criteria.

Accordingly, we advocate an \emph{ego-initiated semantic request--response} paradigm, in which the ego vehicle formulates requests describing its missing planning evidence, while collaborators return request-conditioned responses grounded in their local observations. Guided by this insight, we develop Re$^2$CoDrive, which integrates planning-utility-aware semantic request generation and request-conditioned visual evidence responses to support collaborative trajectory planning. The details are presented in the following section.

\begin{figure*}[t]
    \centering
    \includegraphics[width=\textwidth]{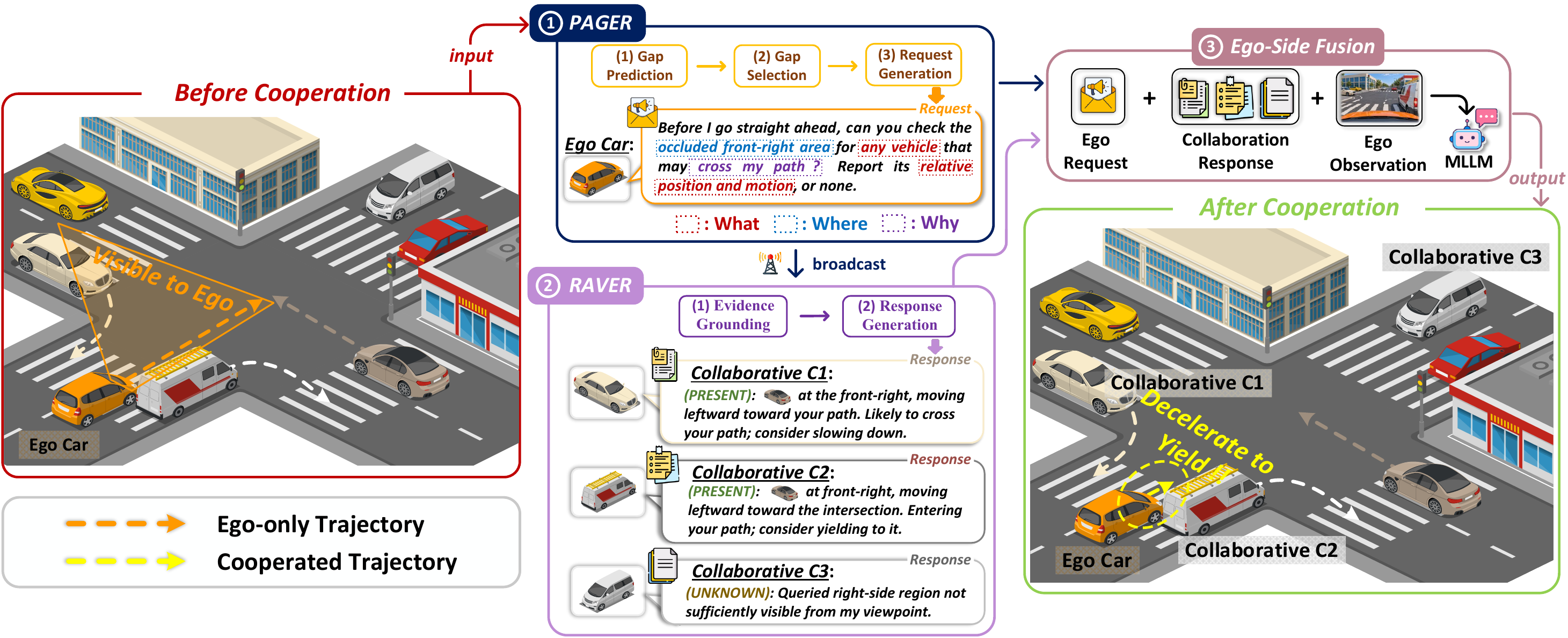}
    \caption{System overview of Re$^2$CoDrive.
    PAGER identifies the ego vehicle's missing planning evidence and generates targeted semantic requests, while RAVER grounds these requests in collaborators' local observations to produce reliability-aware responses. The ego-side fusion module then integrates the returned evidence to refine the initial trajectory.
    The requests and responses are simplified for illustration.} 
    \label{fig:overview}
\end{figure*}

\section{Re$^2$CoDrive Design}
\subsection{Overview}
\label{sec:overview}
Building on the design insight above, Re$^2$CoDrive is a semantic request--response cooperation framework based on MLLMs that enables the ego vehicle to actively acquire collaborative evidence according to its current planning needs and predicted planning value. As illustrated in Figure~\ref{fig:overview}, the framework consists of three key modules: \textcircled{1} \emph{Planning-Utility-Aware Gap-guided Evidence Requester} (PAGER), \textcircled{2} \emph{Request-Aware Visual Evidence Responder} (RAVER), and \textcircled{3} \emph{Ego-Side Response Fusion for Collaborative Planning}.

{\Large$\diamond$}\ \textbf{\textit{Planning-Utility-Aware Gap-guided Evidence Requester (PAGER)}} (\S~\ref{se:pager}):
PAGER identifies missing planning evidence from the ego vehicle's current observations and initial trajectory, estimates the potential planning value of candidate evidence gaps, and selects a gap to formulate a targeted NL request.

{\Large$\diamond$}\ \textbf{\textit{Request-Aware Visual Evidence Responder (RAVER)}} (\S~\ref{se:raver}):
Upon receiving the ego request, RAVER grounds the requested evidence in each collaborator's recent local observations and generates a reliability-aware response with an explicit support state (\texttt{PRESENT}, \texttt{ABSENT}, or \texttt{UNKNOWN}). Supported spatial attributes are transformed into the ego coordinate frame for subsequent planning.

{\Large$\diamond$}\ \textbf{\textit{Ego-Side Response Fusion for Collaborative Planning}} (\S~\ref{se:fusion}):
The ego vehicle integrates its initial planning context, the original request, and the received collaborator responses through prompt-guided evidence arbitration to determine whether and how to refine its initial trajectory.

The detailed design of Re$^{2}$CoDrive is presented in the following section.

\subsection{PAGER: Planning-Utility-Aware Gap-guided Evidence Requester}
\label{se:pager}

The key to ego-initiated cooperation is not merely where additional observations are available, but what evidence is actually needed for the current planning decision. As illustrated in Figure~\ref{fig:illustrated}, regions near the initial trajectory may contain both interacting and non-interacting traffic agents, making trajectory proximity alone insufficient to determine which uncertainty should be resolved. This raises the following question from the ego vehicle's perspective:

\begin{questionbox}
\textit{Ego: What missing evidence should I ask collaborators to verify for my current planning decision?}
\end{questionbox}

An intuitive solution is to simply ask nearby collaborators to inspect their local observations for potential safety risks~\cite{chiu2026v2vllm, you2026v2x}. However, such a generic request leaves two fundamental questions unresolved. \textcircled{1} \textit{\textbf{what information may actually be missing ?}} From its partial observation alone, the ego vehicle cannot directly characterize which unobserved scene elements are relevant to its current plan. Consequently, asking collaborators to perform a broad safety check may return observations that are visible to them but irrelevant to the ego's planning uncertainty, introducing unnecessary communication without improving the resulting trajectory. \textcircled{2} \textit{\textbf{which candidate gap is more valuable to the current plan if resolved ?}}
Even after identifying several potentially relevant uncertainties, they may differ substantially in their potential impact on the current plan. Resolving some gaps may meaningfully improve the resulting trajectory, whereas others may provide only limited planning benefit. Under a limited communication budget, the ego vehicle should therefore prioritize candidate gaps according to their expected planning benefit if the corresponding missing evidence becomes available.

\begin{figure*}[t]
    \centering
    \includegraphics[width=\textwidth]{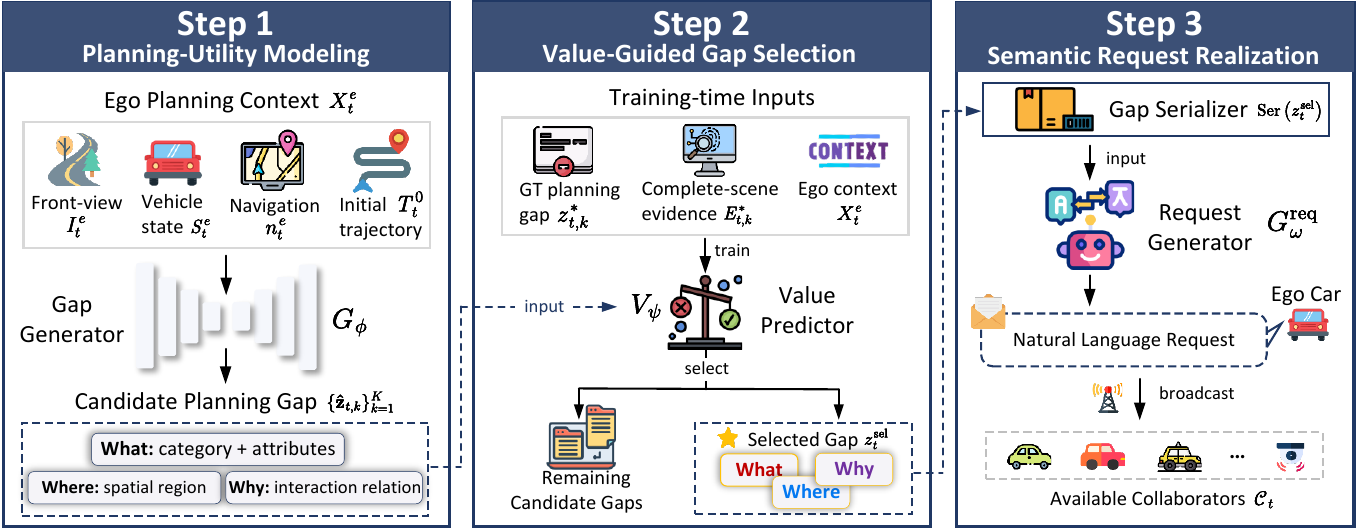}
    \caption{Overview of PAGER, which identifies planning-relevant gaps, selects the most communication-worthy one based on its predicted planning value, and realizes it as a natural-language request for collaborators.}
    \label{fig:pager}
    \vspace{-4 mm}
\end{figure*}

Motivated by these two questions, we design the \textit{Planning-Utility-Aware Gap-guided Evidence Requester (PAGER)}, which explicitly reasons about the ego vehicle's missing planning evidence before formulating a communication request. Rather than directly generating a request from the ego observation, PAGER decomposes this process into three sequential steps, as illustrated in Figure~\ref{fig:pager}. To answer the \textcircled{1} question, \underline{\textbf{Step~1}}: \textit{Planning-Utility Modeling} identifies a set of candidate information gaps that may be relevant to the preliminary plan. To answer the \textcircled{2} question, \underline{\textbf{Step~2}}: \textit{Value-Guided Gap Selection} estimates the expected planning benefit of resolving each candidate gap using an ego-only value predictor and prioritizes the candidate with the highest predicted planning value. Finally, \underline{\textbf{Step~3}}: \textit{Semantic Request Realization} translates the selected structured gap into a compact natural language request that collaborators can interpret directly.

\textbf{Step~1: Planning-Utility Modeling.} To address the first question of \textit{what potentially useful information may be missing from the ego vehicle's current planning context}, we first represent such missing information as a set of structured \emph{candidate planning gaps}. These gaps explicitly describe\textit{ what evidence may be needed}, \textit{where it may matter}, and \textit{why it is potentially relevant to the current plan}. 

To identify missing information, we first establish the ego vehicle's current planning context from its available observations and intended motion. At time $t$, the ego vehicle observes its front-view image $I_t^e$, vehicle state $\mathbf{s}_t^e$, and navigation instruction $\mathbf{n}_t^e$, and obtains an ego-only initial trajectory $\mathbf{T}_t^0$. We then define the ego planning context as $\mathbf{X}_t^e=\left(I_t^e,\mathbf{s}_t^e,\mathbf{n}_t^e,\mathbf{T}_t^0\right), \mathbf{h}_t^e=E_{\mathrm P}\!\left(\mathbf{X}_t^e\right)$, where $E_{\mathrm P}$ is an MLLM-based planning encoder and $\mathbf{h}_t^e$ summarizes the current ego-side planning context. We explicitly include $\mathbf{T}_t^0$ because the relevance of unobserved information depends on the ego vehicle's intended motion. For example, an occluded vehicle may be irrelevant when the ego proceeds straight, but becomes planning-critical when the planned trajectory turns or merges toward its reachable region. The importance of the initial trajectory is further validated by the \emph{w/o Initial Trajectory} ablation in Section~\ref{sec:pager_eevidence_identification}. Based on $\mathbf{h_t^e}$, we then infer potential missing evidence through a planning-gap generator $G_{\phi}$, which predicts a set of $K$ candidate gaps: 
\begin{equation}
\widehat{\mathcal Z}_t=G_{\phi}\!\left(\mathbf{h}_t^e\right)=\left\{\widehat{\mathbf z}_{t,k}\right\}_{k=1}^{K},
\quad\widehat{\mathbf z}_{t,k}=\left(
\widehat e_{t,k},
\widehat c_{t,k},
\widehat a_{t,k},
\widehat g_{t,k},
\widehat r_{t,k}\right).
\end{equation}
Here, $\widehat e_{t,k}\in[0,1]$ denotes the predicted gap-existence confidence; $\widehat c_{t,k}$ specifies the predicted evidence category; $\widehat a_{t,k}$ denotes the attributes to be verified; $\widehat g_{t,k}$ specifies the relevant spatial region; and $\widehat r_{t,k}$ describes the potential interaction with the ego plan. Accordingly, each candidate gap captures three complementary planning semantics: $\textit{What}:(\widehat c_{t,k},\widehat a_{t,k})$, $\textit{Where}:\widehat g_{t,k}$, and $\textit{Why}:\widehat r_{t,k}$.

\begin{figure*}[t]
    \centering
    \includegraphics[width=0.82\textwidth]{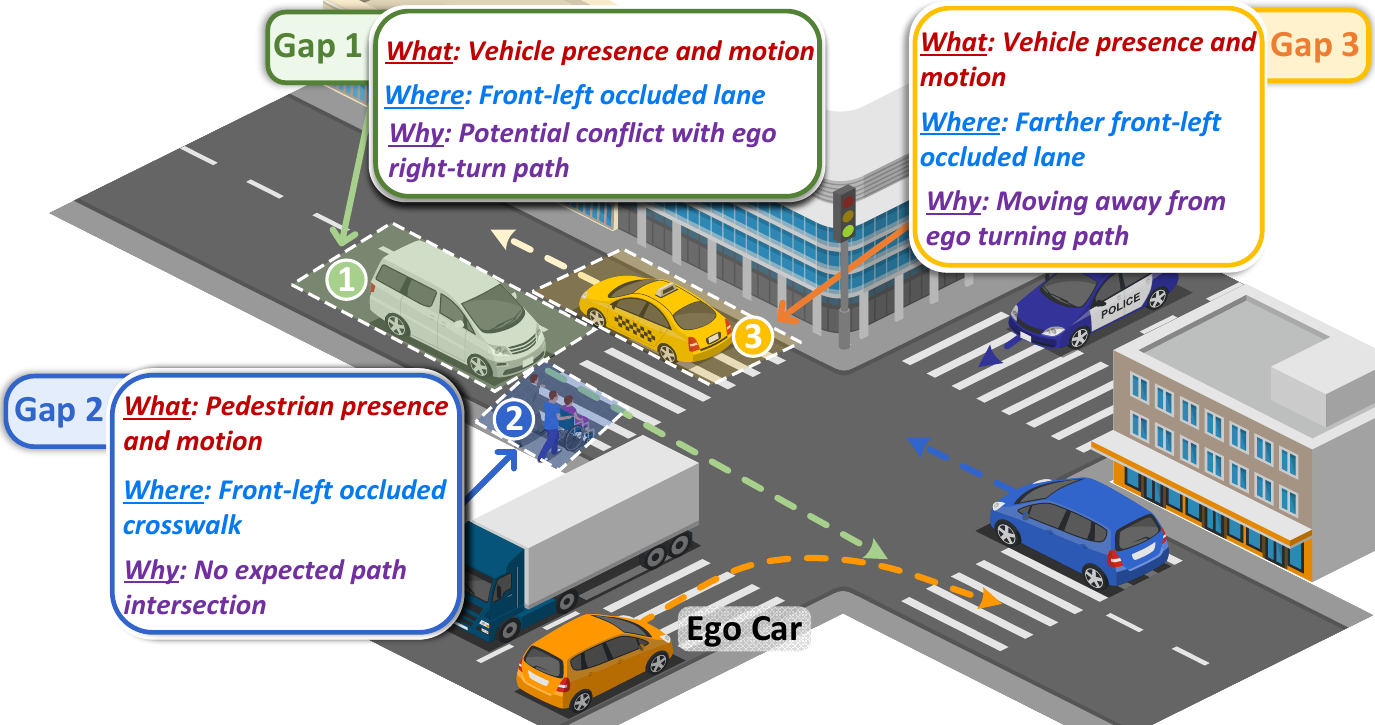}
    \caption{Example of GT candidate planning gaps constructed from complete-scene annotations. All three gaps correspond to scene elements occluded from the ego vehicle. Gap~1 may intersect the ego's planned right-turn trajectory, whereas Gap~2 and Gap~3 exhibit no expected trajectory intersection. Each gap is annotated with its \textit{What--Where--Why} semantics.}
    \label{fig:GT_gap_example}
\end{figure*}

Although missing evidence can be identified from complete-scene information, it is not directly available to the ego vehicle during inference. Therefore, we construct privileged supervision from the synchronized scene during training. At this stage, we distinguish candidate missing evidence from its potential planning value. For each scene element $o_k$, we define a candidate gap based on insufficient ego-side visibility: $e_{t,k}^{*}=\mathbb I\!\left[\mathrm{Vis}_e(o_k)<\tau_{\mathrm{vis}}\right]$, where $\mathrm{Vis}_e(o_k)\in[0,1]$ denotes the visible proportion of $o_k$ from the ego perspective, and $\tau_{\mathrm{vis}}$ is the visibility threshold, set to $0.5$. The remaining fields are constructed from synchronized scene annotations. Specifically, $c_{t,k}^{*}$ specifies the annotated object category, $a_{t,k}^{*}$ identifies the attributes to be verified, such as presence, motion direction, and relative speed, and $g_{t,k}^{*}$ describes the object's spatial region relative to the ego vehicle. Meanwhile, $r_{t,k}^{*}$ characterizes the potential interaction between the object's future motion and the ego's initial trajectory $\mathbf{T}_t^0$. Together, these fields yield the structured supervision target $\mathbf z_{t,k}^{*}=\left(e_{t,k}^{*},c_{t,k}^{*},a_{t,k}^{*},g_{t,k}^{*},r_{t,k}^{*}\right)$. Figure~\ref{fig:GT_gap_example} illustrates three GT candidate planning gaps, constructed from complete-scene annotations, characterized by their \textit{What--Where--Why} semantics and potential interactions with the ego trajectory.

Using the constructed GT gaps as supervision, we train $G_{\phi}$ to predict candidate planning gaps from the ego-side representation $\mathbf h_t^e$. Specifically, we serialize the structured GT gaps into a token sequence $\mathbf y_{1:N_Z}^{*}$ and optimize the generator using
\begin{equation}
\mathcal L_{\mathrm{gap}}
=
-
\sum_{n=1}^{N_Z}
\log p_{\phi}
\left(
y_n^{*}
\mid
\mathbf y_{<n}^{*},\mathbf h_t^e
\right),
\end{equation}
where $p_{\phi}(\cdot)$ denotes the token prediction probability parameterized by $G_{\phi}$, and $y_n^{*}$ denotes the $n$-th token of the serialized GT gaps. This supervision enables $G_{\phi}$ to predict potential missing evidence from partial ego-side observations with consistent \textit{What--Where--Why} semantics. At inference time, $G_{\phi}$ generates candidate gaps using only the ego-side context $\mathbf X_t^e$, without requiring privileged scene information. Step~1 thus identifies potential missing evidence, while Step~2 prioritizes the candidates according to their expected planning benefit if resolved.

\textbf{Step~2: Value-Guided Gap Selection.}
To address the \textcircled{2} question of \textit{which candidate gap is more valuable to the current plan if resolved}, Step~2 introduces a value-guided gap selection mechanism. Although Step~1 identifies a set of candidate planning gaps $\widehat{\mathcal Z}_t$, these gaps differ in their potential planning benefits. Some gaps may substantially improve planning performance if resolved, whereas others may provide only limited benefit. Therefore, PAGER estimates the potential planning benefit of resolving each candidate gap and uses these estimates to guide gap selection. Specifically, Step~2 consists of three procedures: \textit{1) Planning-value supervision label construction}, \textit{2) ego-only value training and prediction}, and \textit{3) Planning-value-guided gap selection}.

\begin{figure*}[t]
    \centering
    \includegraphics[width=0.938\textwidth]{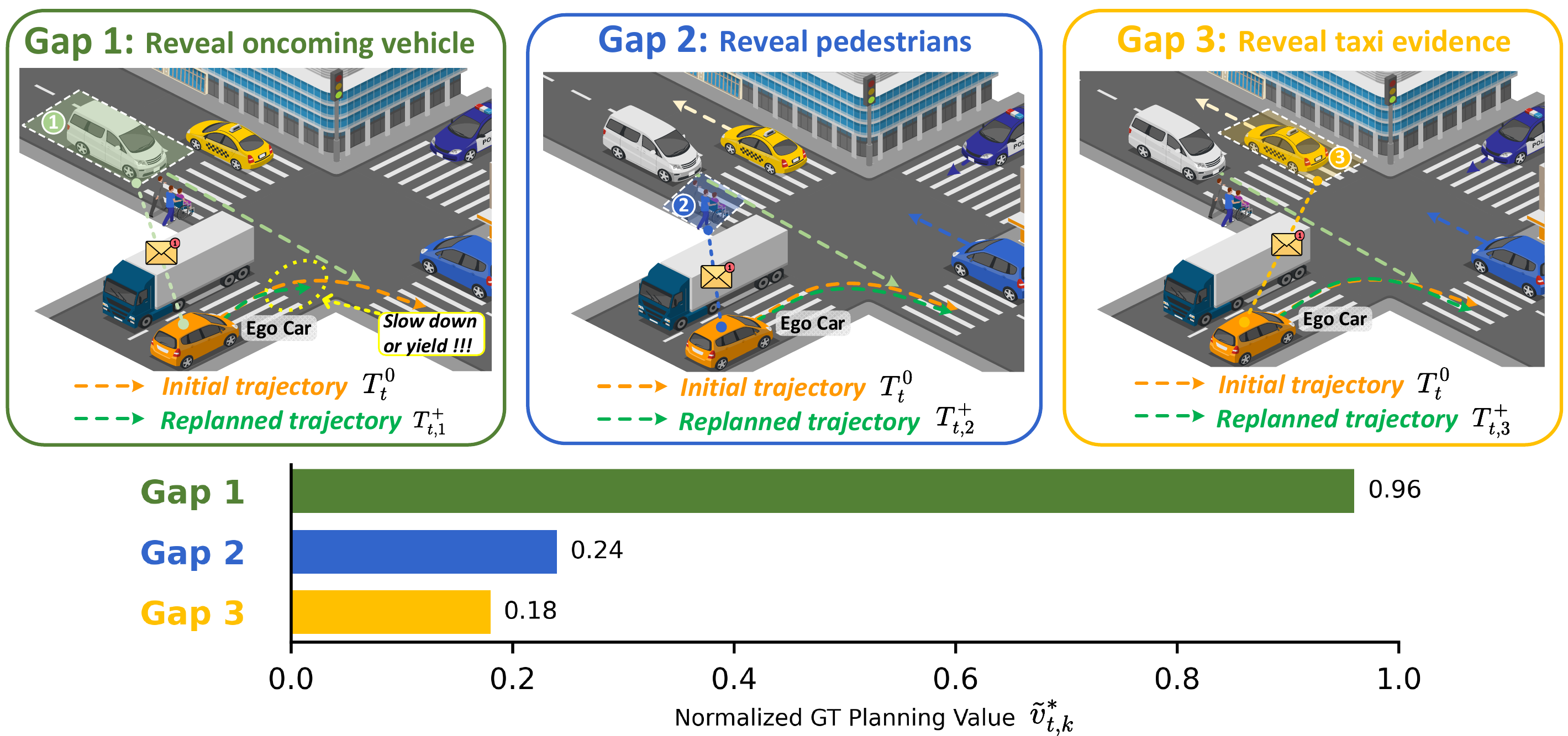}
    \caption{Illustration of counterfactual planning-value label construction.
    Each candidate gap is independently revealed to the ego planner, and the resulting planning gains are normalized to obtain GT planning-value labels. The values are illustrative.}
    \label{fig:GT_value_example}
\end{figure*}

{\Large$\bullet$}\ \textit{Planning-value supervision label construction.} 
The GT candidate gaps constructed in Step~1 represent evidence missing from the ego vehicle's observations, but resolving different gaps may yield different planning benefits. To quantify such differences, we construct planning-value supervision through counterfactual evaluation using the synchronized complete scene during training. Specifically, for each GT candidate gap $\mathbf z_{t,k}^{*}$, we retrieve its corresponding complete-scene evidence $\mathbf E_{t,k}^{*}$ and individually provide it to the trajectory planner $\mathcal P$, together with the same ego planning context $\mathbf X_t^e$: $\mathbf T_{t,k}^{+}=\mathcal P\!\left(\mathbf X_t^e,\mathbf E_{t,k}^{*}\right)$, where $\mathbf T_{t,k}^{+}$ denotes the counterfactual trajectory obtained when the evidence associated with gap $k$ is provided. In addition, to evaluate the resulting planning performance, we define a planning objective that jointly considers trajectory accuracy and collision risk: $\mathcal J_t(\mathbf T)=\mathcal E_{\mathrm{traj}}\!\left(\mathbf T,\mathbf T_t^{*}\right)+\lambda_{\mathrm{col}}\mathcal R_{\mathrm{col}}(\mathbf T)$, where $\mathbf T_t^{*}$ denotes the ego GT future trajectory, $\mathcal E_{\mathrm{traj}}$ measures trajectory error, and $\mathcal R_{\mathrm{col}}$ measures collision-related risk. We then assign each GT candidate gap a planning-value label according to the reduction in planning cost after revealing its corresponding evidence: $v_{t,k}^{*}=\Big[\mathcal J_t(\mathbf T_t^{0})-\mathcal J_t(\mathbf T_{t,k}^{+})\Big]_{+}, [x]_{+}=\max(0,x)$. A larger $v_{t,k}^{*}$ indicates greater potential planning benefit if the corresponding evidence is available, whereas a value near zero indicates limited or no improvement. For value predictor training, we retain all planning instances, including those in which all candidate gaps have zero planning value, to support no-request decisions. We normalize these values to $[0,1]$ using the maximum planning value across all training samples as a shared scaling factor, yielding the supervision targets $\widetilde{v}_{t,k}^{*}$. As illustrated in Figure~\ref{fig:GT_value_example}, each GT candidate gap is paired with its corresponding planning-value label, showing how different missing evidence can yield different improvements in trajectory planning. These gap-value pairs provide supervision for the subsequent ego-only value predictor. Notably, complete-scene evidence is used only during training-time label construction and is unavailable at inference time.

{\Large$\bullet$}\ \textit{Ego-only value training and prediction.}
The constructed planning-value labels provide supervision for learning the potential planning benefit of individual candidate gaps. Since complete-scene evidence is unavailable during inference, we train an ego-only value predictor $V_{\psi}$ using the ego planning representation $\mathbf h_t^e$ and the predicted candidate gaps $\widehat{\mathbf z}_{t,k}$. Specifically, each supervised candidate is associated with its corresponding normalized GT planning-value label $\widetilde v_{t,k}^{*}$, and the predictor is optimized using
\begin{equation}
\mathcal L_{\mathrm{value}}
=
\frac{1}{K}
\sum_{k=1}^{K}
\operatorname{SmoothL1}\!\left(
V_{\psi}(\mathbf h_t^e,\widehat{\mathbf z}_{t,k}),
\widetilde v_{t,k}^{*}
\right),
\label{eq:planning_value_loss}
\end{equation}

\begin{figure*}[t]
    \centering
    \subfloat[Compositional Request Template]{
        \includegraphics[width=0.435\textwidth]{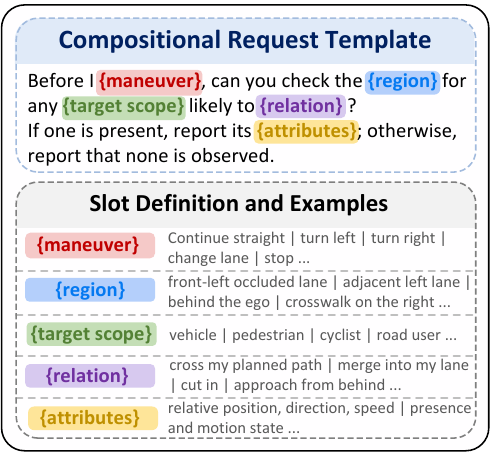}
        \label{fig:templ}
    }
    \hfill
    \subfloat[Example of Generated NL Request]{
        \includegraphics[width=0.535\textwidth]{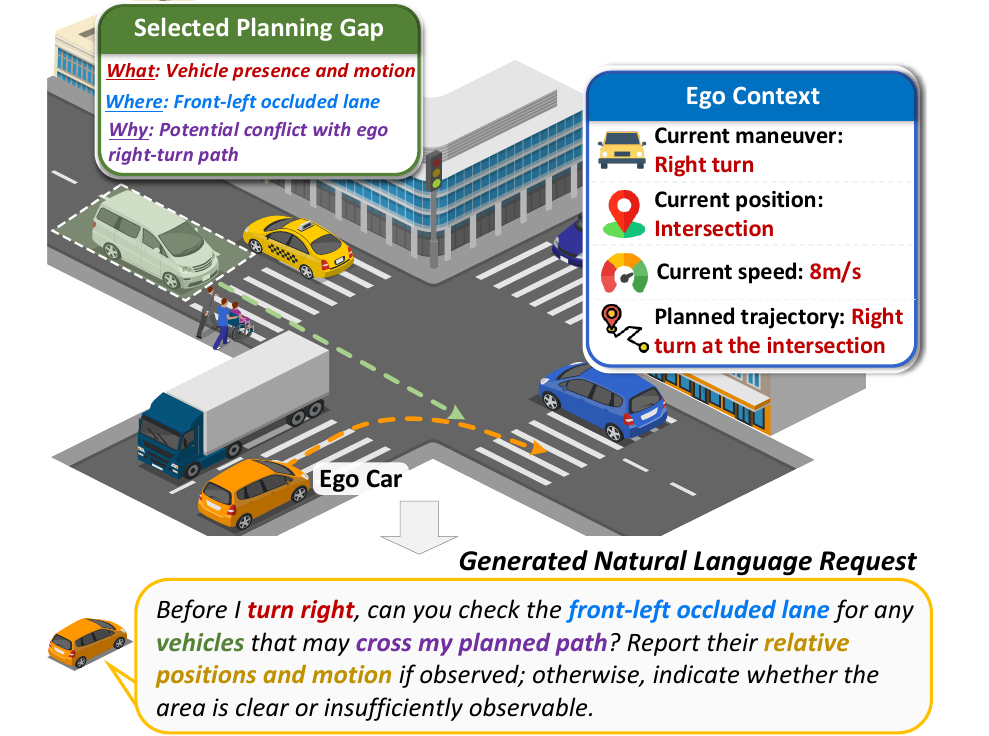}
        \label{fig:req_example}
    }
    \caption{Example of semantic request realization.
    (a) A compositional request template used to construct reference requests from structured planning gaps.
    (b) An example of converting a selected gap and ego planning context into a NL request.}
    \label{fig:request_example}
\end{figure*}

where $K$ denotes the number of aligned candidate-gap and value-label pairs used for supervision. At inference time, $V_{\psi}$ estimates the planning value of each candidate generated in Step~1: $\widehat v_{t,k}=V_{\psi}\!\left(\mathbf h_t^e,\widehat{\mathbf z}_{t,k}\right), \widehat v_{t,k}\in[0,1]$, where $\widehat v_{t,k}$ represents the predicted potential planning benefit of resolving candidate $\widehat{\mathbf z}_{t,k}$ without requiring complete-scene evidence.

{\Large$\bullet$}\ \textit{Planning-value-guided gap selection.}
\label{sec:gap_selection}
To prioritize candidate gaps that are most likely to yield meaningful planning benefits, we jointly consider gap-existence confidence and predicted planning value. Because relying solely on existence confidence may favor genuine evidence gaps whose resolution offers little planning benefit, whereas relying solely on predicted planning value may prioritize speculative gaps with high estimated benefits despite insufficient support from the ego-side planning context. Therefore, combining the two favors candidates with both credible gap existence and high estimated planning benefit. Specifically, we combine the predicted gap-existence confidence $\widehat e_{t,k}$ from Step~1 with the predicted planning value $\widehat v_{t,k}$ to compute a selection score: $s_{t,k}=\widehat e_{t,k}\widehat v_{t,k}$. Here, the multiplicative score down-weights candidates with low confidence in either gap existence or planning benefit. Consistent with the no-request option defined in Section~\ref{se:countfactual_evalution}, PAGER initiates cooperation only when the highest selection score exceeds a request activation threshold $\tau_{\mathrm{req}}$, which is set to $0$ by default. Specifically, we set $k_t^{\mathrm{sel}}=\arg\max_k s_{t,k}$ if $\max_k s_{t,k}>\tau_{\mathrm{req}}$, and $k_t^{\mathrm{sel}}=0$ otherwise, where $0$ denotes the no-request option. When $k_t^{\mathrm{sel}}>0$, the selected gap $\mathbf z_t^{\mathrm{sel}}=\widehat{\mathbf z}_{t,k_t^{\mathrm{sel}}}$ is passed to Step~3 for semantic request generation; otherwise, no request is issued. The effectiveness of jointly considering gap-existence confidence and predicted planning value is further validated through the Existence-Only and Value-Only ablations in Section~\ref{sec:pager_effectiveness}.

\textbf{Step~3: Semantic Request Realization.}
Although the selected gap $\mathbf z_t^{\mathrm{sel}}$ characterizes the missing evidence through structured \textit{What--Where--Why} semantics, it must be expressed as an explicit request to avoid ambiguity in collaborators' understanding of the requested evidence and facilitate their responses. To this end, we introduce a semantic request generator $G_{\omega}^{\mathrm{req}}$ that converts the selected gap into an NL request: $\widetilde R_t=G_{\omega}^{\mathrm{req}}\left(\operatorname{Ser}(\mathbf z_t^{\mathrm{sel}}),\mathbf X_t^e\right)$, where $\operatorname{Ser}(\cdot)$ serializes the selected gap while preserving the required evidence (\textit{What}), ego-relative spatial region (\textit{Where}), and potential planning interaction (\textit{Why}). The generator is fine-tuned on gap--request pairs automatically constructed using a compositional request template, as illustrated in Figure~\ref{fig:request_example}\subref{fig:templ}.
During inference, invalid generations are replaced by template-based requests to ensure valid outputs. As illustrated in Figure~\ref{fig:request_example}\subref{fig:req_example}, the selected planning gap is converted into an NL request that incorporates the ego planning context and specifies the evidence to be verified and the attributes to be reported. The resulting request $R_t$, together with the ego vehicle's current pose (position and heading) and initial trajectory, is then broadcast to available collaborators, enabling them to interpret ego-relative spatial references and generate request-conditioned evidence responses.

\begin{figure*}[t]
    \centering
    \includegraphics[width=\textwidth]{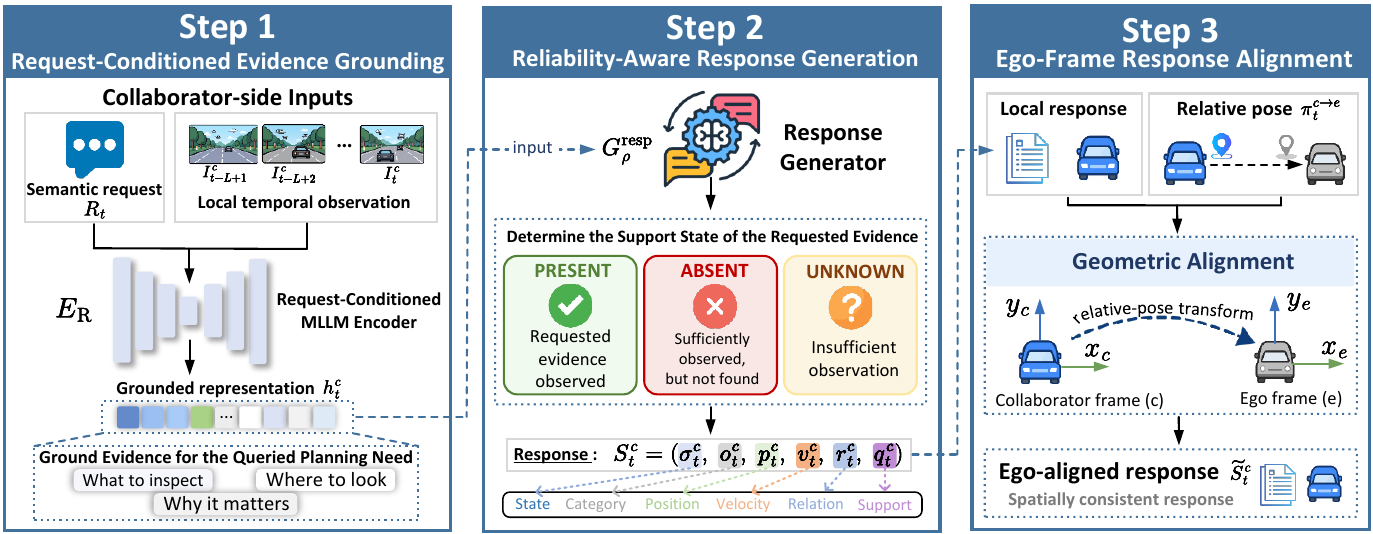}
    \caption{Overview of RAVER. RAVER grounds the ego request in the collaborator's local temporal observations, generates a reliability-aware semantic response by distinguishing \texttt{PRESENT}, \texttt{ABSENT}, and \texttt{UNKNOWN} evidence states, and aligns the resulting spatial information to the ego coordinate frame for collaborative trajectory planning.}
    \label{fig:raver}
\end{figure*}

\subsection{RAVER: Request-Aware Visual Evidence Responder}
\label{se:raver}
Once PAGER formulates the semantic request $R_t$ based on the selected planning gap, the collaborator must determine what request-relevant evidence can be reliably established from its local visual observations. This task involves two key challenges. First, the collaborator may observe numerous traffic agents unrelated to the request, and transmitting such information introduces unnecessary communication overhead without necessarily benefiting the ego vehicle's planning decision. Second, the requested region or interaction may be occluded or outside the collaborator's field of view, making the absence of observable evidence insufficient to establish that the queried traffic agent is absent. Therefore, an effective response must not only extract request-relevant visual evidence but also distinguish between confirmed presence, confirmed absence, and unresolved uncertainty. This raises a complementary question on the collaborator side:

\begin{questionbox}
\textit{Collaborator: What request-relevant evidence can I verify from my observations, and what remains uncertain?}
\end{questionbox}

To address this question, we develop the \textit{Request-Aware Visual Evidence Responder (RAVER)} for each collaborator. Given the ego vehicle's semantic request $R_t$, RAVER examines its recent local visual observations to identify request-relevant evidence and assess its reliability, rather than generating a generic scene description. Importantly, the absence of observed evidence does not necessarily imply the absence of the queried traffic agent, particularly when the relevant region is occluded or insufficiently observed. As illustrated in Figure~\ref{fig:raver}, RAVER comprises three sequential steps. \underline{\textbf{Step~1}}: \textit{Request-Conditioned Evidence Grounding} interprets the request and grounds the queried information in the collaborator's local visual observations. \underline{\textbf{Step~2}}: \textit{Reliability-Aware Response Generation} evaluates the available evidence and generates a concise semantic response indicating confirmed presence (\texttt{PRESENT}), confirmed absence (\texttt{ABSENT}), or unresolved uncertainty (\texttt{UNKNOWN}). Finally, \underline{\textbf{Step~3}}: \textit{Ego-Frame Response Alignment} transforms the reported spatial information, when available, from the collaborator's local coordinate frame into the current ego coordinate frame for subsequent collaborative trajectory planning.

\begin{figure*}[t]
    \centering
    \includegraphics[width=0.68\textwidth]{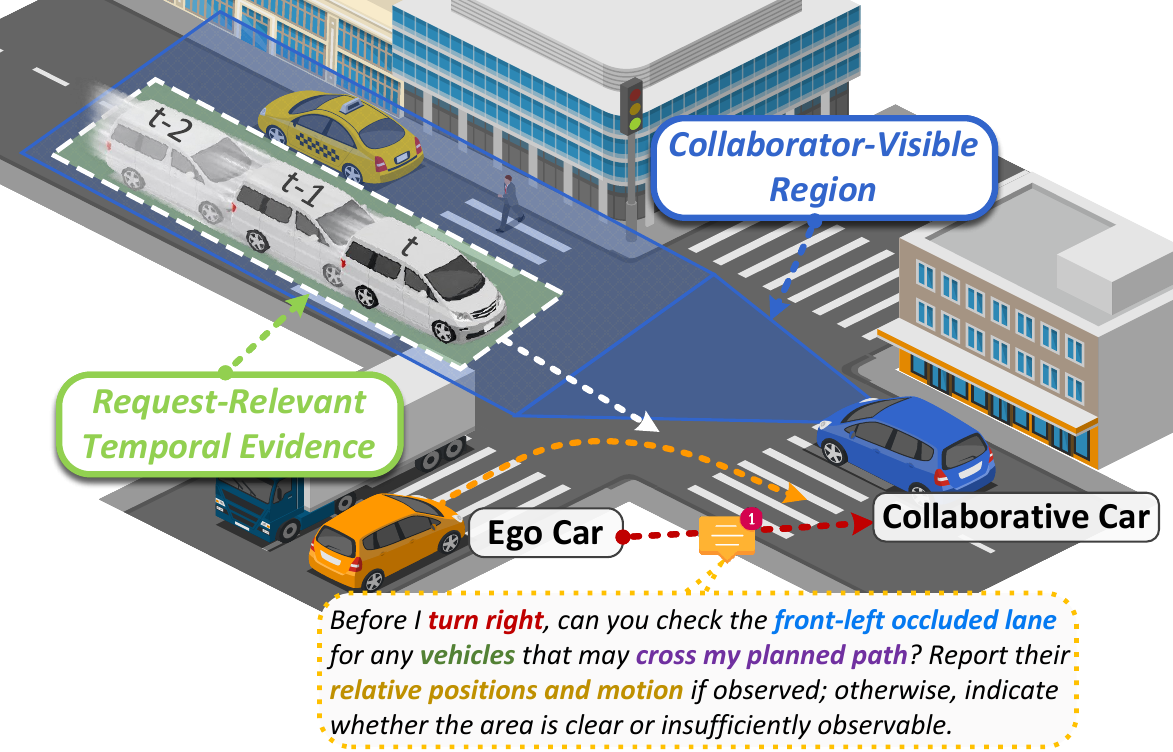}
    \caption{Illustration of request-conditioned visual evidence grounding. The \textcolor{myblue}{\textbf{blue region}} represents the collaborator's observable area, while the white vehicle (\textcolor{mygreen}{\textbf{green region}}) positions illustrate temporal motion cues relevant to the ego vehicle's request.}
    \label{fig:raver_grounding}
\end{figure*}

\textbf{Step~1: Request-Conditioned Evidence Grounding.}
To answer the ego vehicle's request, the collaborator must identify visual evidence relevant to the queried planning need from its local observations. Since the ego vehicle's pose is transmitted along with the request, the collaborator first uses the received ego pose and its own pose to transform the requested ego-relative spatial region into its local coordinate frame, thereby establishing a consistent spatial reference for subsequent evidence grounding. In addition, many requests involve dynamic traffic interactions, such as whether a vehicle is approaching an intersection or moving toward the ego vehicle's planned path, which may not be reliably inferred from a single-frame observation. As illustrated in Figure~\ref{fig:raver_grounding}, the ego request directs the collaborator to examine a specific region and identify temporal motion cues associated with potentially conflicting traffic agents, rather than all observable participants. 
Specifically, for each collaborator $c\in\mathcal{C}_t$, we utilize a sequence of recent visual observations available in the dataset, denoted as $\mathcal{I}_t^{c}=\left\{I_{t-L+1}^{c},\ldots, I_t^{c}\right\}$, where $I_{\tau}^{c}$ denotes the visual observation at time $\tau$, and $L$ represents the temporal observation length. These observations are processed locally to capture temporal motion cues without transmitting raw visual data to the ego vehicle. 
Given the semantic request $R_t$, RAVER jointly encodes the request and temporal observations as $\mathbf{h}_t^{c}=E_{\mathrm R}\left(R_t,\mathcal{I}_t^{c}\right)$, where $E_{\mathrm R}$ denotes the collaborator-side MLLM-based encoder, and $\mathbf{h}_t^{c}$ represents the resulting request-conditioned multimodal features. Specifically, the request guides evidence grounding by specifying \emph{what} traffic participant or condition needs to be examined, \emph{where} the relevant evidence may appear, and \emph{why} its state matters to the ego vehicle's planning decision. By jointly considering these constraints and temporal visual cues, RAVER focuses on observations associated with the queried region or interaction, rather than unrelated traffic participants. Importantly, this step establishes the correspondence between the request and potentially relevant visual evidence without presuming that the queried information is observable. The resulting representation $\mathbf{h}_t^{c}$ is passed to Step~2, where RAVER assesses whether the available observations sufficiently support a reliable response.

\textbf{Step~2: Reliability-Aware Response Generation.} 
Although Step~1 identifies visual cues relevant to the ego request, their availability does not necessarily guarantee sufficient evidence to answer it reliably. In particular, \emph{not observing the requested evidence is different from confirming its absence}. A queried traffic agent may remain unobserved due to occlusion or limited field of view, while its motion or interaction may remain uncertain even when the agent is visible. Treating such incomplete observations as definitive evidence may therefore lead to misleading responses and unsafe planning decisions.

To distinguish these cases, RAVER represents the support state of the queried evidence as \begin{equation}
\sigma_t^{c}
\in
\{
\texttt{PRESENT},
\texttt{ABSENT},
\texttt{UNKNOWN}
\},
\label{eq:raver_states}
\end{equation}
where \texttt{PRESENT} indicates that the requested evidence is visually supported; \texttt{ABSENT} indicates that the queried region is sufficiently observable, but no matching evidence is found; and \texttt{UNKNOWN} indicates that the available observations are insufficient to establish either conclusion. Noticeably, these states characterize the requested evidence rather than merely the detection of a traffic agent. Given the request-conditioned representation $\mathbf{h}_t^{c}$ from Step~1, the response generator $G_{\rho}^{\mathrm{resp}}$ jointly produces the evidence support state and a compact semantic response: $S_t^{c}=G_{\rho}^{\mathrm{resp}}\left(\mathbf{h}_t^{c}\right)=\left(\sigma_t^{c},o_t^{c},\mathbf{p}_t^{c},\mathbf{v}_t^{c},r_t^{c},q_t^{c}\right)$, where $o_t^{c}$ denotes the target category, $\mathbf{p}_t^{c}$ and $\mathbf{v}_t^{c}$ represent its position and velocity in the collaborator-local coordinate frame, $r_t^{c}$ describes its relation to the queried planning context, and $q_t^{c}$ characterizes the available observational support, such as visibility or confidence. These attributes are included only when requested and sufficiently supported by visual evidence. For \texttt{ABSENT} and \texttt{UNKNOWN}, unavailable attributes are omitted, while the response explicitly conveys confirmed absence or unresolved uncertainty.

\begin{figure*}[t]
    \centering
    \subfloat[Observability-Aware Support States]{
        \includegraphics[width=0.96\textwidth]
        {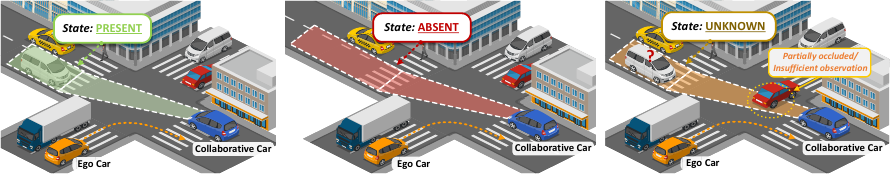}
        \label{fig:raver_states_a}}
    \par\vspace{-3mm}
    \subfloat[Request-Conditioned Semantic Responses (Single-Collaborator Example)]{
        \includegraphics[width=0.96\textwidth]
        {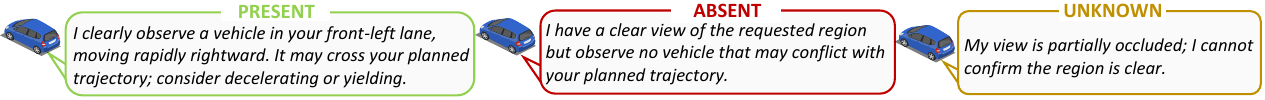}
        \label{fig:raver_samples_b}}
    \vspace{-2mm}
    \caption{
    Illustration of observability-aware response generation in RAVER.
    (a) Given the same ego request, the queried evidence is classified as \texttt{PRESENT} when visually supported, \texttt{ABSENT} when the queried region is sufficiently observable but no matching evidence is found, or \texttt{UNKNOWN} when observation is insufficient for a reliable determination.
    (b) Corresponding request-conditioned semantic response examples that convey confirmed evidence, verified absence, or unresolved uncertainty.}
    \label{fig:state_reliable}
\end{figure*}

To train $G_{\rho}^{\mathrm{resp}}$, we construct request-specific supervision using synchronized collaborator observations and complete-scene annotations. For each request, the target response retains only evidence relevant to the queried planning need, with its support state determined by the collaborator's actual observability.
Specifically, as shown in Figure~\ref{fig:state_reliable}\subref{fig:raver_states_a}, \texttt{PRESENT} is assigned when the requested evidence is visually supported, whereas \texttt{ABSENT} requires sufficient observation of the queried region without matching evidence. Otherwise, the response is labeled \texttt{UNKNOWN}, preventing unobservable evidence from being incorrectly treated as absent. The structured target is serialized into a token sequence $\mathbf{y}_{1:N_S}^{c,*}$, and the collaborator-side MLLM is fine-tuned through teacher-forced autoregressive supervision:
\begin{equation}
\mathcal{L}_{\mathrm{resp}}
=
-\frac{1}{N_S}
\sum_{n=1}^{N_S}
\log p_{\rho}
\left(
y_n^{c,*}
\mid
\mathbf{y}_{<n}^{c,*},
\mathbf{h}_t^{c}
\right),
\label{eq:raver_response_loss}
\end{equation}
where $N_S$ denotes the target response length and $p_{\rho}(\cdot)$ is the conditional token-generation probability. This supervision encourages RAVER to generate request-relevant responses that distinguish visually supported evidence from unresolved uncertainty.

\textbf{Step~3: Ego-Frame Response Alignment.} 
Although Step~2 determines what evidence each collaborator can reliably provide, the reported spatial attributes remain expressed in the collaborator's local coordinate frame. Since different collaborators use different local frames, their spatial information cannot be directly compared or fused by the ego planner. We therefore apply a deterministic geometric transformation to align the available spatial and motion attributes with the current ego coordinate frame. Let $\boldsymbol{\pi}_t^{c\rightarrow e}$ denote the time-aligned relative pose mapping coordinates from collaborator $c$'s local frame to the ego coordinate frame. This relative pose can be obtained from the ego pose transmitted with the request and the collaborator's own pose. Let $\mathbf{R}_{c\rightarrow e}=\mathbf{R}(\theta_t^{c\rightarrow e})$ and $\mathbf{t}_{c\rightarrow e}$ denote the corresponding rotation matrix and translation vector. For responses containing valid spatial attributes, the reported position and velocity are transformed as
$\mathbf p_t^{e} = \mathbf{R}_{c\rightarrow e} \mathbf p_t^{c} + \mathbf{t}_{c\rightarrow e},\mathbf v_t^{e} = \mathbf{R}_{c\rightarrow e} \mathbf v_t^{c}$. 

Notably, we perform this transformation outside the MLLM, separating request-conditioned semantic reasoning from deterministic geometric alignment. The transformation is applied only to spatial attributes supported by the available observations, while the evidence support state $\sigma_t^c$ and other semantic response fields are preserved. As illustrated in Figure~\ref{fig:state_reliable}\subref{fig:raver_samples_b}, the resulting ego-aligned response $\widetilde{S}_t^c$, which contains the support state and semantic attributes generated in Step~2, is then returned to the ego vehicle, providing spatially consistent evidence for subsequent trajectory planning.

\subsection{Ego-Side Response Fusion for Collaborative Planning}
\label{se:fusion}
After receiving the ego-aligned collaborator responses, the ego vehicle must determine how the returned evidence should influence its current trajectory. Unlike generic perception outputs, these responses are conditioned on the ego vehicle's specific planning need and explicitly indicate whether the requested evidence is supported, absent, or unresolved. Therefore, effective fusion requires interpreting both the semantic content and support state of each response in relation to the initial trajectory, rather than indiscriminately aggregating collaborative information. This raises the final question in the request--response cooperation process:
\begin{questionbox}
{\textit{Ego: How should I refine my current trajectory using the received evidence while accounting for unresolved uncertainty?}}
\end{questionbox}

\begin{figure*}[t]
    \centering
    \includegraphics[width=\textwidth]{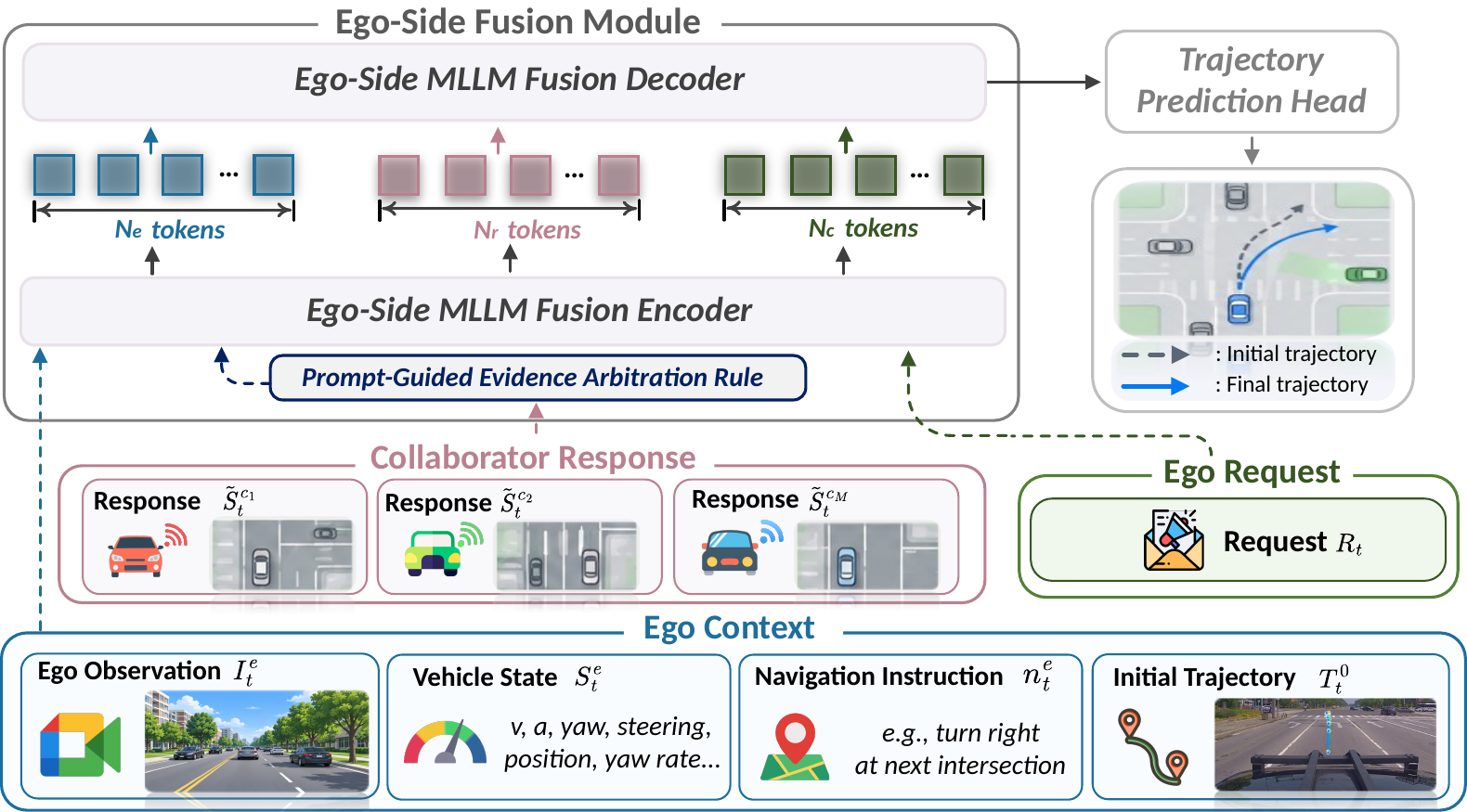}
    \caption{
    Illustration of support-state-aware ego-side response fusion in Re$^{2}$CoDrive.}
    \label{fig:ego_fusion}
    \vspace{-4 mm}
\end{figure*}

To address this question, as illustrated in Figure~\ref{fig:ego_fusion}, we develop an ego-side multimodal fusion module that jointly reasons over the \emph{\textcolor{egocontext}{\textbf{ego context}}}, the \emph{\textcolor{egorequest}{\textbf{semantic request}}}, and the request-conditioned \emph{\textcolor{coopresponse}{\textbf{collaborator responses}}}. Unlike conventional approaches that primarily fuse raw observations~\cite{you2026v2x} or intermediate features~\cite{chiu2026v2vllm,liu2025toward,xie2024towards}, Re$^{2}$CoDrive leverages semantic evidence associated with the ego vehicle's current planning uncertainty, together with its observational support state, to guide trajectory refinement. 
Given the ego observation $I_t^e$, vehicle state $\mathbf{s}_t^e$, navigation instruction $\mathbf{n}_t^e$, initial trajectory $\mathbf{T}_t^0$, semantic request $R_t$, and ego-aligned collaborator responses $\{\widetilde{S}_t^c\}_{c\in\mathcal{C}_t}$, the fusion model predicts the final trajectory:
\begin{equation}
\widehat{\mathbf{T}}_t
=
G_{\eta}^{\mathrm{fus}}
\left(
I_t^e,
\mathbf{s}_t^e,
\mathbf{n}_t^e,
\mathbf{T}_t^0,
R_t,
\{\widetilde{S}_t^c\}_{c\in\mathcal{C}_t}
\right),
\label{eq:fusion}
\end{equation}
where $G_{\eta}^{\mathrm{fus}}$ denotes the ego-side multimodal fusion model.

To ensure reliable trajectory refinement, the fusion module interprets the planning implications of collaborator responses based on their reported evidence support states, rather than treating all responses as equivalent. Specifically, \texttt{PRESENT} provides visually supported evidence of a queried traffic agent or interaction, \texttt{ABSENT} provides negative evidence within a sufficiently observed region, and \texttt{UNKNOWN} indicates unresolved uncertainty that must not be interpreted as confirmed absence. These states provide complementary information for determining whether and how the initial trajectory should be refined. Beyond interpreting individual evidence states, the fusion module must also reconcile responses from multiple collaborators, whose reported support states may differ even for the same ego request. For example, collaborator A may report \texttt{PRESENT} for an approaching vehicle, while collaborator B returns \texttt{UNKNOWN} due to insufficient visibility. In this case, A's supported evidence should be retained, since B's uncertainty does not contradict A's observation. To handle such cases, we incorporate request-aware evidence arbitration rules directly into the fusion prompt. The model is instructed to examine each response's relevance to the original request, spatial coverage, and observational support before interpreting its planning implications. As summarized in Table~\ref{tab:response_arbitration}, supported positive evidence is retained despite unresolved observations, while negative evidence is accepted only within sufficiently observed regions. Under consistent supervision for the same queried condition and matched spatial coverage, \texttt{PRESENT} and \texttt{ABSENT} are mutually exclusive; thus, their simultaneous occurrence is excluded from the table. If contradictory predictions arise during inference, the disagreement is preserved as unresolved uncertainty rather than interpreted as confirmed absence. Guided by these prompt-based arbitration rules, the fusion model jointly interprets the supported evidence, remaining uncertainty, and initial planning context. Rather than assigning a predefined driving action to each support state, it learns how the received information should influence the ego vehicle's planned motion. The fused representation is processed by the MLLM fusion decoder and subsequently passed to a trajectory prediction head, which produces the final trajectory:
\begin{equation}
\widehat{\mathbf{T}}_t
=
\left\{
\hat{\mathbf{p}}_{t,\tau}
\right\}_{\tau=1}^{H},
\qquad
\hat{\mathbf{p}}_{t,\tau}
=
(\hat{x}_{t,\tau},\hat{y}_{t,\tau}),
\label{eq:trajectory_output}
\end{equation}
where $H$ denotes the number of future waypoints and $\tau$ indexes the prediction steps.

\begin{table*}[t]
\centering
\caption{Prompt-guided evidence arbitration for multi-collaborator responses to the same ego request. \stateyes\ and \stateno\ indicate whether each support state occurs among the responses. Cases containing both \texttt{PRESENT} and \texttt{ABSENT} are excluded.}
\label{tab:response_arbitration}
\footnotesize
\setlength{\tabcolsep}{4pt}
\renewcommand{\arraystretch}{1.25}

\begin{tabularx}{0.95\textwidth}{
    >{\centering\arraybackslash}p{0.055\textwidth}
    >{\centering\arraybackslash}p{0.055\textwidth}
    >{\centering\arraybackslash}p{0.065\textwidth}
    @{\hspace{3pt}}!{\vrule width 0.8pt}@{\hspace{6pt}}
    >{\raggedright\arraybackslash}X
}
\toprule
\texttt{PRESENT}
&
\texttt{ABSENT}
&
\texttt{UNKNOWN}
&
\textbf{Evidence Arbitration Strategy}
\\
\midrule
\stateyes & \stateno & \stateyes &
Retain supported positive evidence while preserving
uncertainty in unverified regions.
\\
\stateyes & \stateno & \stateno &
Fuse supported positive evidence while avoiding
duplicate reports.
\\
\stateno & \stateyes & \stateyes &
Accept verified negative evidence within its
observable coverage; preserve uncertainty elsewhere.
\\
\stateno & \stateyes & \stateno &
Accept verified negative evidence only within
its supported coverage.
\\
\stateno & \stateno & \stateyes &
Preserve unresolved uncertainty without
assuming clearance.
\\
\stateno & \stateno & \stateno &
No valid collaborator response;
rely on the ego-only planning context.
\\
\bottomrule
\end{tabularx}
\end{table*}

Although the prompt-based arbitration rules guide evidence interpretation, they do not directly determine how the received evidence should modify the ego vehicle's trajectory. Therefore, we train the fusion model and its trajectory prediction head using GT future trajectories to learn how request-conditioned evidence should influence trajectory planning. During training, the semantic request and collaborator responses serve as fixed conditioning inputs, preserving their evidence support states and visually supported attributes. The trajectory prediction head maps the fused representation to future waypoints, which are supervised by the GT trajectory to optimize the trainable parameters $\eta$. Specifically, given the GT future trajectory $\mathbf{T}_t^{*}=\{\mathbf{p}_{t,\tau}^{*}\}_{\tau=1}^{H}$, we optimize the model using
\begin{equation}
\mathcal{L}_{\mathrm{fus}}
=
\mathcal{L}_{\mathrm{traj}}
+
\lambda_{\mathrm{dyn}}
\mathcal{L}_{\mathrm{dyn}},
\label{eq:fusion_loss}
\end{equation}
where $\mathcal{L}_{\mathrm{traj}}$ supervises trajectory accuracy and $\mathcal{L}_{\mathrm{dyn}}$ encourages consistency with the GT motion profile. Both terms are formulated using the Smooth L1 loss~\cite{girshick2015fast}, as follows:
\begin{equation}
\mathcal{L}_{\mathrm{traj}}
=
\frac{1}{H}
\sum_{\tau=1}^{H}
\operatorname{SmoothL1}
\left(
\hat{\mathbf{p}}_{t,\tau},
\mathbf{p}_{t,\tau}^{*}
\right),
\label{eq:fusion_traj_loss}
\end{equation}

\begin{equation}
\mathcal{L}_{\mathrm{dyn}}
=
\frac{1}{H-2}
\sum_{\tau=2}^{H-1}
\operatorname{SmoothL1}
\left(
\Delta^2\hat{\mathbf{p}}_{t,\tau},
\Delta^2\mathbf{p}_{t,\tau}^{*}
\right),
\label{eq:fusion_dyn_loss}
\end{equation}

\begin{equation}
\begin{aligned}
\Delta^2\hat{\mathbf{p}}_{t,\tau}
&=
\hat{\mathbf{p}}_{t,\tau+1}
-
2\hat{\mathbf{p}}_{t,\tau}
+
\hat{\mathbf{p}}_{t,\tau-1},\\
\Delta^2\mathbf{p}_{t,\tau}^{*}
&=
\mathbf{p}_{t,\tau+1}^{*}
-
2\mathbf{p}_{t,\tau}^{*}
+
\mathbf{p}_{t,\tau-1}^{*}.
\end{aligned}
\label{eq:trajectory_difference}
\end{equation}
Here, $\lambda_{\mathrm{dyn}}$ controls the contribution of motion consistency regularization, which aligns the predicted second-order trajectory differences with those of the GT trajectory while preserving necessary motion variations during turning and collision avoidance.

Together, prompt-guided evidence arbitration and trajectory-supervised learning enable the fusion model to incorporate both supported evidence and unresolved uncertainty into ego-vehicle trajectory refinement. In this way, Re$^{2}$CoDrive completes the planning-utility-aware request--response process by connecting targeted evidence acquisition with the ego vehicle's final trajectory planning.

\section{Experimental Results and Analysis}

\subsection{Experimental Setting}
\label{sec:experimental_setup}
\textbf{Dataset and Base Models.} 
The experiments are conducted on VLA4CoDrive~\cite{boroujeni2026vla4codrive}, a CARLA-based~\cite{dosovitskiy2017carla} cooperative driving dataset that provides synchronized multi-vehicle observations and future trajectory annotations across eight towns and eight weather conditions. Each driving episode involves an ego vehicle and collaborating vehicles with complementary viewpoints, supporting the evaluation of cooperative trajectory planning. The observations are sampled at 10 Hz, with a planning horizon of 2 seconds. In addition, to assess the applicability of Re$^2$CoDrive across different MLLMs, we adopt two representative models as backbones. Qwen3-VL-4B-Instruct~\cite{bai2025qwen3} (hereafter referred to as Qwen3) is a 4B-parameter MLLM with visual understanding and spatial reasoning capabilities. LLaVA-OneVision-2-8B-Instruct~\cite{an2026llava} (hereafter referred to as LLaVA2) is an 8B-parameter MLLM that employs a OneVision-style visual encoder for multimodal perception and understanding. For both backbones, we employ module-specific LoRA adaptation~\cite{hu2021lora} and evaluate Re$^2$CoDrive on the same dataset under an identical planning protocol.

\textbf{Evaluation Metrics.} 
To evaluate Re$^2$CoDrive in terms of planning accuracy, safety, and communication efficiency, three metrics are adopted: L2 displacement error (L2), collision rate (CR), and communication overhead (Comm). Specifically, \textcircled{1} {L2} measures the Euclidean distance between the predicted and GT ego-vehicle positions at each evaluation horizon, reported in meters (m). Lower L2 values indicate higher trajectory planning accuracy. \textcircled{2} {CR} measures the percentage of predicted ego trajectories that result in collisions with surrounding traffic participants. Following the collision assessment principle in CoDriving~\cite{liu2025toward}, a collision is identified when the spatial footprints of the ego vehicle and any surrounding participant overlap during the evaluated horizon. Lower CR values indicate fewer collision occurrences. \textcircled{3} {Comm} measures the average amount of transmitted data per planning instance, reported in kilobytes (KB). The communication payload includes raw images, intermediate features, or natural language messages, depending on the method. For Re$^2$CoDrive, Comm is calculated from the actual serialized byte sizes of both ego-generated requests and collaborator responses. Lower Comm values indicate higher communication efficiency.

\textbf{Baseline Settings.} 
To evaluate the effectiveness of Re$^2$CoDrive, we compare it against an ego-only baseline and five representative cooperative driving methods. The ego-only baseline (No Cooperation) predicts future trajectories using only the ego vehicle's local observations, without collaborative information sharing. The cooperative methods are categorized according to their information-sharing strategies: 1) planning-agnostic information sharing, including V2X-VLM~\cite{you2026v2x}, V2V-LLM~\cite{chiu2026v2vllm}, and UniV2X~\cite{yu2025end}; and 2) planning-guided feature selection, including CoDriving~\cite{liu2025toward} and Plan2Comm~\cite{xie2024towards}. We reimplement or adapt these methods to the VLA4CoDrive benchmark while preserving their respective communication strategies. All methods are evaluated on the same test subset and prediction horizons, with communication overhead measured based on their transmitted data.

\textbf{Implementation Details.} 
For PAGER, gap supervision is constructed from scene annotations and ego planning context, specifying \textit{what--where--why} semantics. Planning-value targets are derived through counterfactual evaluation, combining collision-risk reduction, trajectory-error reduction, and trajectory change with weights of $0.55$, $0.25$, and $0.20$, respectively. The value predictor is trained using Smooth L1 and pairwise ranking losses, while the request decoder is optimized with autoregressive supervision. For RAVER, each request is paired with up to three consecutive frames from the collaborator's recent observation history to generate structured responses containing evidence states and object-level information. A region-coverage threshold of $0.65$ distinguishes \texttt{ABSENT} from \texttt{UNKNOWN}. RAVER uses LoRA with rank 16, scaling factor 32, and dropout 0.05, and is trained for four epochs with a learning rate of $10^{-5}$ and an effective batch size of 128. For ego-side fusion, a two-layer MLP head predicts 20 future waypoints at 0.1-s intervals from the fused MLLM representation. The training objective combines a Smooth L1 trajectory loss and a second-order motion consistency loss with weights of $1$ and $0.1$, respectively. The fusion model is trained for six epochs with an effective batch size of 64, using learning rates of $5\times10^{-6}$ for LoRA and $10^{-4}$ for the trajectory head.

\begin{table}[t]
\centering
\caption{Overall comparison of trajectory planning performance and communication overhead on VLA4CoDrive. The best, second-best, and third-best results under each backbone are highlighted in \BestResult{red}, \SecondResult{blue}, and \ThirdResult{green}, respectively.}
\label{tab:overall_performance}
\normalsize
\setlength{\tabcolsep}{3.1pt}
\renewcommand{\arraystretch}{0.95}

\begin{adjustbox}{max width=\linewidth}
\begin{tabular}{
@{}clcccA!{\GroupDivider}cccA!{\GroupDivider}A@{}
}
\toprule

\multirow[c]{2}{*}{\textbf{Model}}
& \multicolumn{1}{l}{
    \multirow[c]{2}{*}{\textbf{Method}}}
& \multicolumn{4}{c!{\GroupDivider}}{
    \textbf{L2 Error (m)}$\downarrow$}
& \multicolumn{4}{c!{\GroupDivider}}{
    \textbf{CR (\%)}$\downarrow$}
& \\

\cmidrule(lr){3-6}
\cmidrule(lr){7-10}

& & 1s & 1.5s & 2s & \textbf{Avg.}
& 1s & 1.5s & 2s & \textbf{Avg.}
& \multirow[c]{-2}{*}{\textbf{Comm (KB)}$\downarrow$} \\

\midrule

\multirow[c]{7}{*}{\textbf{Qwen3}}
& Ego-only
& 0.5451 & 0.9316 & 1.4201 & 0.9656
& \ThirdResult{0.0278} & 0.1743 & 0.5026 & 0.2349
& -- \\

& V2X-VLM~\cite{you2026v2x}
& 0.6032 & 1.1271 & 2.4396 & 1.3900
& \BestResult{0.0000} & 0.1464 & 0.8593 & 0.3352
& 8,100 \\

& V2V-LLM~\cite{chiu2026v2vllm}
& \SecondResult{0.2489} & 0.4118 & 0.6727 & 0.4445
& \BestResult{0.0000} & 0.0244 & 0.1171 & 0.0472
& 161.7568 \\

& UniV2X~\cite{yu2025end}
& 0.2793 & \ThirdResult{0.4060}
& \SecondResult{0.5964} & \ThirdResult{0.4273}
& \SecondResult{0.0059} & \ThirdResult{0.0110}
& \ThirdResult{0.0718} & \ThirdResult{0.0296}
& 129.3984 \\

& CoDriving~\cite{liu2025toward}
& 0.3357 & 0.5296 & 0.7478 & 0.5377
& 0.0946 & 0.1035 & 0.1569 & 0.1183
& \ThirdResult{33.1484} \\

& Plan2Comm~\cite{xie2024towards}
& \ThirdResult{0.2755} & \SecondResult{0.3810}
& \ThirdResult{0.6031} & \SecondResult{0.4199}
& \BestResult{0.0000} & \SecondResult{0.0074}
& \BestResult{0.0118} & \BestResult{0.0064}
& \SecondResult{25.1258} \\

\rowcolor{HighlightPink}
& \textbf{Re$^2$CoDrive}
& \BestResult{0.2127} & \BestResult{0.3527}
& \BestResult{0.5182}
& \cellcolor{AvgOnPink}\BestResult{0.3612}
& \SecondResult{0.0059} & \BestResult{0.0073}
& \SecondResult{0.0532}
& \cellcolor{AvgOnPink}\SecondResult{0.0221}
& \cellcolor{AvgOnPink}\BestResult{2.4209} \\

\midrule

\multirow[c]{7}{*}{\textbf{LLaVA2}}
& Ego-only
& 0.5911 & 0.8139 & 1.2834 & 0.8961
& 0.0939 & 0.1902 & 0.7699 & 0.3513
& -- \\

& V2X-VLM~\cite{you2026v2x}
& 0.6210 & 0.9717 & 1.5608 & 1.0512
& 0.0979 & 0.1281 & 0.2048 & 0.1435
& 8,100 \\

& V2V-LLM~\cite{chiu2026v2vllm}
& 0.2974 & 0.4865 & 0.7240 & 0.5027
& 0.1537 & 0.2812 & 0.3789 & 0.2713
& 206.7568 \\

& UniV2X~\cite{yu2025end}
& 0.2594 & 0.4249 & 0.6474 & 0.4439
& \ThirdResult{0.0445} & 0.0668 & 0.1647 & 0.0920
& 129.3921 \\

& CoDriving~\cite{liu2025toward}
& \ThirdResult{0.2341} & \ThirdResult{0.3955}
& \ThirdResult{0.5887} & \ThirdResult{0.4061}
& \SecondResult{0.0178} & \SecondResult{0.0111}
& \SecondResult{0.0178} & \ThirdResult{0.0156}
& \ThirdResult{33.1484} \\

& Plan2Comm~\cite{xie2024towards}
& \SecondResult{0.2193} & \BestResult{0.2708}
& \SecondResult{0.4216} & \SecondResult{0.3039}
& \BestResult{0.0000} & \ThirdResult{0.0116}
& \BestResult{0.0139} & \SecondResult{0.0085}
& \SecondResult{30.0762} \\

\rowcolor{HighlightPink}
& \textbf{Re$^2$CoDrive}
& \BestResult{0.1839} & \SecondResult{0.2723}
& \BestResult{0.3822}
& \cellcolor{AvgOnPink}\BestResult{0.2795}
& \BestResult{0.0000} & \BestResult{0.0000}
& \ThirdResult{0.0249}
& \cellcolor{AvgOnPink}\BestResult{0.0083}
& \cellcolor{AvgOnPink}\BestResult{2.3602} \\

\bottomrule
\end{tabular}
\end{adjustbox}
\end{table}

\subsection{Overall Performance of Re$^2$CoDrive}
\label{sec:overall_performance}

To evaluate whether planning-utility-aware semantic cooperation can improve trajectory planning accuracy and safety while reducing communication overhead, Re$^2$CoDrive is compared with an ego-only baseline and five representative cooperative driving methods under two MLLM backbones. Table~\ref{tab:overall_performance} reports the results in terms of L2 error, collision rate (CR), and communication overhead (Comm). For the overall comparison, we report the results averaged over five independent experimental runs.
\textcircled{1} \textit{Planning Accuracy.}
Re$^2$CoDrive achieves the lowest average L2 errors of 0.3612 m and 0.2795 m under Qwen3 and LLaVA2, respectively, representing reductions of 62.6\% and 68.8\% compared with ego-only planning. Compared with Plan2Comm, the strongest cooperative baseline in terms of average L2 error, Re$^2$CoDrive further reduces the error by 14.0\% and 8.0\% under the two backbones, respectively. These results demonstrate the effectiveness of request-conditioned evidence sharing in improving trajectory planning accuracy.
\textcircled{2} \textit{Planning Safety.}
Re$^2$CoDrive reduces the average CR from 0.2349\% to 0.0221\% under Qwen3 and from 0.3513\% to 0.0083\% under LLaVA2, corresponding to reductions of 90.6\% and 97.6\% over ego-only planning. Although Plan2Comm achieves a lower CR under Qwen3 (0.0064\%), Re$^2$CoDrive achieves better planning accuracy. Under LLaVA2, Re$^2$CoDrive achieves the lowest average CR of 0.0083\%, indicating its effectiveness in reducing potential collisions.
\textcircled{3} \textit{Communication Efficiency.}
Re$^2$CoDrive incurs only 2.4209 KB and 2.3602 KB per planning instance under Qwen3 and LLaVA2, respectively, achieving the lowest communication overhead among all cooperative methods. Compared with Plan2Comm, the most communication-efficient existing cooperative baseline, Re$^2$CoDrive reduces communication overhead by 90.4\% and 92.2\%, respectively. These results highlight the advantage of exchanging compact, planning-relevant semantic information over transmitting raw observations or intermediate features.

\subsection{Effectiveness in Challenging Driving Scenarios}
\label{sec:challenging_scenarios}

\begin{figure*}[t]
    \centering
    \begin{minipage}[t]{0.224\textwidth}
        \centering
        \includegraphics[width=\linewidth]{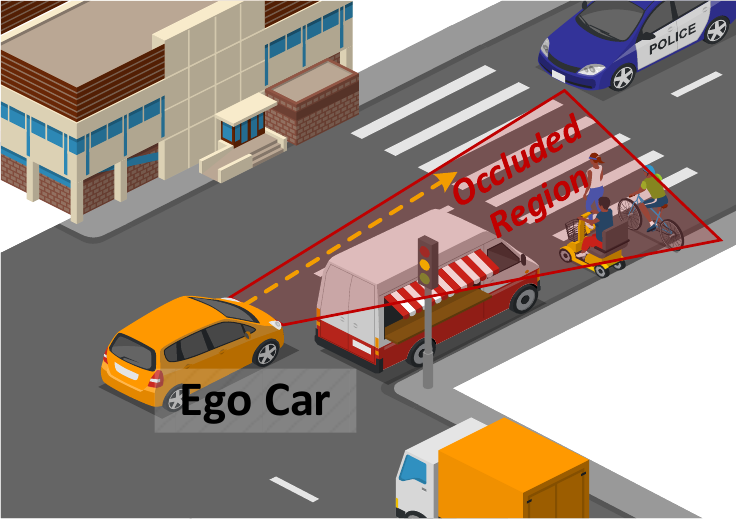}
        \par\vspace{2pt}
        \small (a) Occlusion
    \end{minipage}%
    \hspace{0.006\textwidth}%
    \begin{minipage}[t]{0.245\textwidth}
        \centering
        \includegraphics[width=\linewidth]{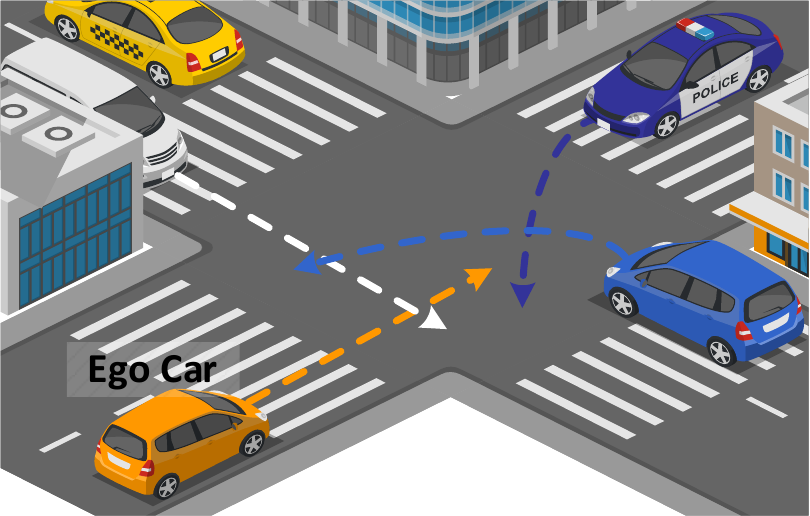}
        \par\vspace{2pt}
        \small (b) Intersection
    \end{minipage}%
    \hspace{0.006\textwidth}%
    \begin{minipage}[t]{0.245\textwidth}
        \centering
        \includegraphics[width=\linewidth]{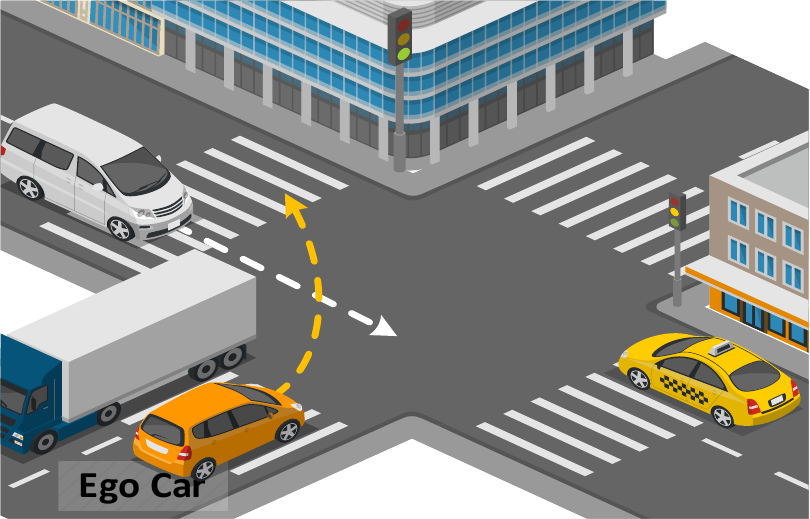}
        \par\vspace{2pt}
        \small (c) Turning
    \end{minipage}%
    \hspace{0.006\textwidth}%
    \begin{minipage}[t]{0.266\textwidth}
        \centering
        \includegraphics[width=\linewidth]{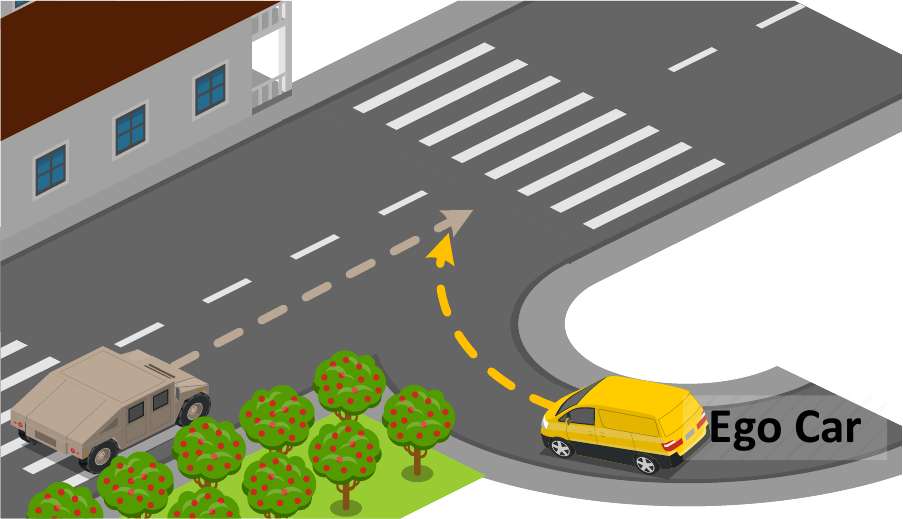}
        \par\vspace{2pt}
        \small (d) Merge
    \end{minipage}
    \caption{Representative examples of four challenging driving scenarios.}
    \label{fig:scenario_examples}
\end{figure*}

\begin{figure*}[t]
    \centering
    \includegraphics[width=\textwidth]{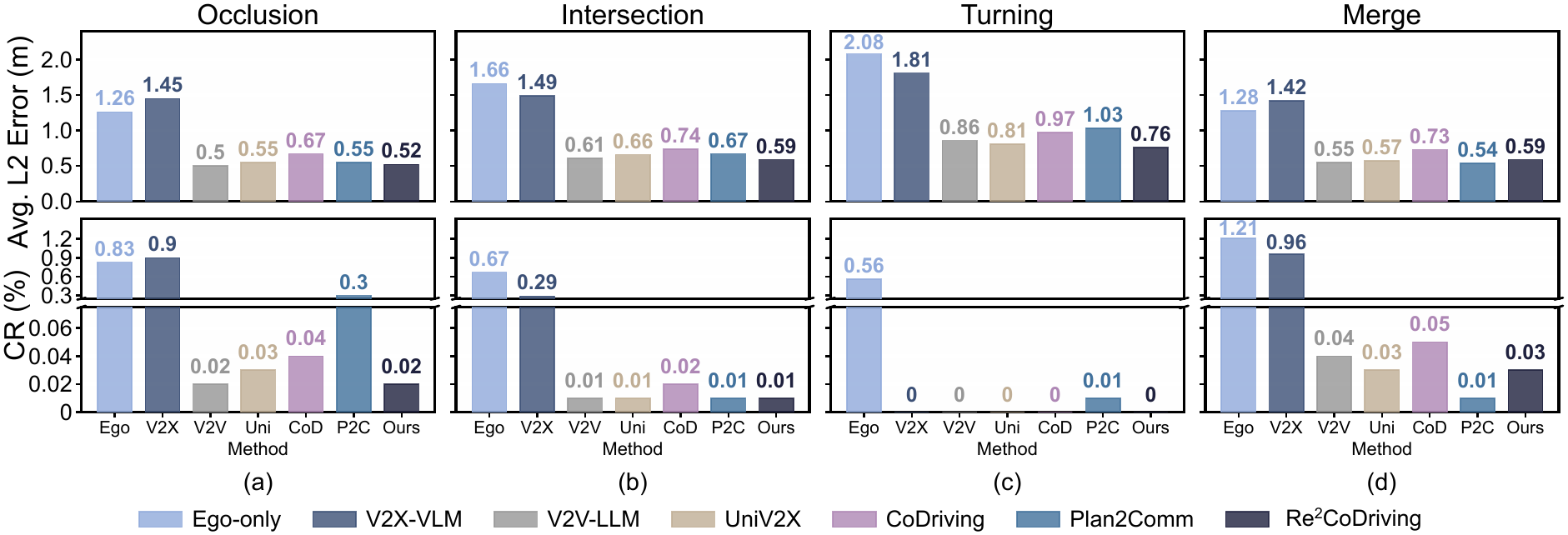}
    \caption{Scenario-wise comparison of average L2 error and CR across four challenging driving scenarios. Lower values indicate better planning accuracy and safety.}
    \label{fig:scenario_challenge}
\end{figure*}

To further investigate the effectiveness of cooperation in challenging driving conditions, we conduct a scenario-wise evaluation on four representative scenarios, as illustrated in Figure~\ref{fig:scenario_examples}: \textit{Occlusion}, \textit{Intersection}, \textit{Turning}, and \textit{Merge}. These scenarios involve limited visibility, complex traffic interactions, or increased planning uncertainty, where additional information from collaborating vehicles can be particularly valuable. Using Qwen3 as the backbone, we compare Re$^2$CoDrive with the ego-only baseline and five cooperative methods in terms of average L2 error and collision rate (CR), as shown in Figure~\ref{fig:scenario_challenge}. Specifically, in the \textit{Intersection} and \textit{Turning} scenarios, Re$^2$CoDrive reduces the average L2 error by 64.20\% and 70.66\%, respectively, compared with Ego-only, outperforming all cooperative baselines. It also achieves the lowest CR of 0.01\% in Intersection and 0\% collisions in Turning. In the \textit{Occlusion} scenario, Re$^2$CoDrive reduces the average L2 error from 1.26 m to 0.52 m and CR from 0.83\% to 0.02\%, achieving performance close to the strongest baseline. For the \textit{Merge} scenario, although several feature-sharing methods achieve slightly better results, Re$^2$CoDrive still reduces the average L2 error by 54.10\% and CR from 1.21\% to 0.03\% compared with Ego-only. These results demonstrate that planning-utility-aware semantic cooperation can effectively improve trajectory planning accuracy and reduce collision risks in challenging driving scenarios, particularly when the ego vehicle requires complementary evidence to resolve planning uncertainty.

\subsection{Effectiveness of PAGER}
\label{sec:pager_evaluation}
To evaluate the effectiveness of PAGER, we investigate two key questions:

\textbf{{RQ1:}} Can PAGER accurately identify the ego vehicle's missing planning evidence and characterize its \textit{What}--\textit{Where}--\textit{Why} semantics?

\textbf{{RQ2:}} Can PAGER prioritize the missing evidence that provides the greatest actual benefit to ego trajectory planning? 

To this end, we address these questions through two complementary experiments on missing evidence identification and planning-value-guided evidence selection, respectively.

\subsubsection{RQ1: Accuracy of Missing Evidence Identification}
\label{sec:pager_eevidence_identification}
To answer RQ1, we evaluate whether PAGER can accurately identify missing planning evidence and characterize its \textit{What}--\textit{Where}--\textit{Why} semantics. We also compare PAGER with two variants: \textcircled{1} {Vision-Only Gap Generator}, which relies solely on ego visual observations, and \textcircled{2} {w/o Initial Trajectory}, which retains ego observations, vehicle states, and navigation information but excludes the initial trajectory. These variants examine the contributions of planning context and the initial trajectory to missing evidence identification, respectively. 
Specifically, we evaluate all methods on the VLA4CoDrive test subset using GT candidate gap annotations derived from synchronized complete-scene data, with Qwen3 as the backbone under identical training and evaluation protocols. We evaluate predicted candidate gaps against GT annotations using four metrics: \textcircled{1} {What F1}, assessing evidence targets and attributes; \textcircled{2} {Where Accuracy}, evaluating spatial localization; \textcircled{3} {Why Accuracy}, assessing potential interactions with the ego's planned trajectory; and \textcircled{4} {Gap F1}, measuring the precision and recall of complete gap identification. The first three metrics evaluate individual semantic components on one-to-one aligned candidate gaps, while Gap F1 requires all three components to match the corresponding GT gap simultaneously. Higher values indicate better performance across all metrics.

As shown in Table~\ref{tab:pager_gap_identification}, PAGER achieves the highest Gap F1 of 77.29\%, outperforming Vision-Only and w/o Initial Trajectory by 13.36\% and 4.84\%, respectively. While all methods achieve comparable What F1 scores (95.53\%--96.35\%), PAGER shows more pronounced improvements in Where and Why Accuracy. In particular, incorporating the initial trajectory improves Where Accuracy from 82.56\% to 88.64\% and Why Accuracy from 80.53\% to 89.43\%, corresponding to gains of 6.08\% and 8.90\%, respectively. These results suggest that the initial trajectory primarily helps identify where missing evidence is relevant and why it may affect the ego vehicle's current plan, rather than merely recognizing evidence targets. Overall, the results validate the effectiveness of planning-context-aware gap modeling in identifying and characterizing missing planning evidence.

\begin{table}[t]
\centering
\caption{Accuracy of missing planning evidence identification. The best results are highlighted in bold.}
\label{tab:pager_gap_identification}
\small
\setlength{\tabcolsep}{7pt}
\renewcommand{\arraystretch}{1.25}
\begin{tabular}{l|cccc}
\toprule
\textbf{Method}
& \textbf{What F1}$\uparrow$
& \textbf{Where Acc.}$\uparrow$
& \textbf{Why Acc.}$\uparrow$
& \textbf{Gap F1}$\uparrow$ \\
\midrule
Vision-Only
& \textbf{96.35\%}
& 79.56\%
& 75.29\%
& 63.93\% \\
w/o Initial Trajectory
& 95.53\%
& 82.56\%
& 80.53\%
& 72.45\% \\
\midrule
\textbf{PAGER}
& 96.27\%
& \textbf{88.64\%}
& \textbf{89.43\%}
& \textbf{77.29\%} \\
\bottomrule
\end{tabular}
\vspace{-4 mm}
\end{table}

\begin{figure*}[t]
    \centering
    \subfloat[Top-1 Selection Match]{
        \includegraphics[width=0.31\textwidth]
        {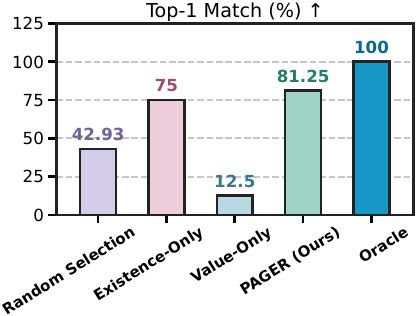}
        \label{fig:pager_selection_a}}
    \hspace{0.01\textwidth}
    \subfloat[Normalized Planning Regret]{
        \includegraphics[width=0.31\textwidth]
        {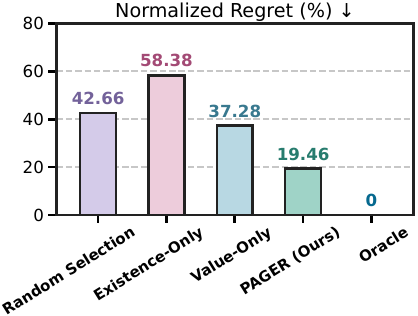}
        \label{fig:pager_selection_b}}
    \hspace{0.01\textwidth}
    \subfloat[Signed Planning Benefit]{
        \includegraphics[width=0.31\textwidth]
        {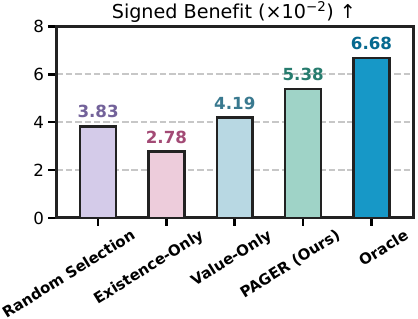}
        \label{fig:pager_selection_c}}
    \caption{Effectiveness of planning-value-guided gap selection. PAGER is compared with alternative selection strategies and the candidate-set-specific oracle.}
    \label{fig:pager_selection}
\end{figure*}

\subsubsection{RQ2: Effectiveness of Planning-Value-Guided Evidence Selection}
\label{sec:pager_effectiveness}
This experiment evaluates whether PAGER can prioritize the candidate evidence gap whose resolution provides the greatest benefit to ego trajectory planning. To this end, we compare PAGER against three gap selection strategies:
\textcircled{1} \textit{Random Selection}, which randomly selects a candidate gap;
\textcircled{2} \textit{Existence-Only}, which selects the gap with the highest predicted existence confidence; and
\textcircled{3} \textit{Value-Only}, which selects the gap with the highest predicted planning value. In contrast, PAGER jointly considers gap-existence confidence and predicted planning value. For a fair comparison, all methods operate on the same PAGER-predicted candidate gap set evaluated in RQ1, with each selecting one gap from instances containing at least two candidates. Additionally, to avoid underestimating the selection effectiveness if the candidate set identified in RQ1 omits the most valuable gap, we follow the counterfactual evaluation procedure in Section~\ref{se:countfactual_evalution} to establish an oracle upper bound based on the maximum planning benefit achievable within this candidate set. 

Following the evaluation metrics defined in Section~\ref{mismatch_metric}, we assess gap selection effectiveness from three perspectives: \textit{Top-1 Selection Match} (selection accuracy relative to the oracle), \textit{Normalized Planning Regret} (lost planning value relative to the oracle), and \textit{Signed Planning Benefit} (average downstream planning impact). The results are presented in Figure~\ref{fig:pager_selection}. PAGER achieves the highest Top-1 Selection Match of 81.25\% among non-oracle methods, outperforming Random Selection (42.93\%), Existence-Only (75.00\%), and Value-Only (12.50\%). More importantly, PAGER obtains the lowest Normalized Planning Regret of 19.46\%, compared with 42.66\%, 58.38\%, and 37.28\% for the three baselines, respectively. This improvement is further reflected in its mean Signed Planning Benefit of $5.38\times10^{-2}$, exceeding all competing strategies and reaching approximately 80.5\% of the oracle benefit ($6.68\times10^{-2}$). Interestingly, although Existence-Only achieves a relatively high Top-1 Selection Match, it yields the lowest planning benefit ($2.78\times10^{-2}$), indicating that selection accuracy alone does not fully capture the planning consequences of incorrect selections. Conversely, Value-Only achieves a higher planning benefit ($4.19\times10^{-2}$) despite its low selection match, further highlighting the importance of evaluating downstream planning outcomes. By jointly considering gap-existence confidence and predicted planning value, PAGER achieves both more accurate evidence selection and greater planning benefit, demonstrating the effectiveness of the proposed joint selection strategy in Section~\ref {sec:gap_selection}.

\subsection{Effectiveness of RAVER}
\label{sec:raver_evaluation}
To evaluate the effectiveness of RAVER, we investigate two key questions:

\textbf{{RQ1:}} Can RAVER accurately ground the ego vehicle's \textit{What}--\textit{Where}--\textit{Why} request in relevant objects and regions within the collaborator's local observations?

\textbf{RQ2:} How do RAVER's reliability-aware responses contribute to ego-vehicle trajectory planning, and how do changes in evidence support states affect planning accuracy and collision risk?

To this end, we conduct two complementary experiments to evaluate request-conditioned evidence grounding and examine the impact of reliability-aware responses and their support states on trajectory planning accuracy and collision risk, respectively.

\subsubsection{RQ1: Accuracy of Request-Conditioned Evidence Grounding}
To answer RQ1, we evaluate RAVER's ability to ground the ego vehicle's \textit{What}--\textit{Where}--\textit{Why} requests in collaborators' local temporal observations, identifying requested traffic agents and their potential interactions with the ego's planned trajectory. We conduct experiments on VLA4CoDrive using Qwen3 as the backbone and compare RAVER against a generic baseline and two ablated variants:
\textcircled{1} \textit{Generic Scene Description}, which describes local observations without conditioning on the ego request;
\textcircled{2} \textit{w/o Where}, which removes the request's spatial constraints; and
\textcircled{3} \textit{w/o Why}, which removes its planning-interaction constraints.
In contrast, RAVER retains the complete \textit{What}--\textit{Where}--\textit{Why} request.
We evaluate grounding accuracy using three metrics:
\textcircled{1} \textit{Object F1}, measuring precision and recall for requested traffic objects;
\textcircled{2} \textit{Where Accuracy}, measuring correct ego-relative localization; and
\textcircled{3} \textit{Why Target Accuracy}, measuring whether grounded targets satisfy the requested interaction constraints. Higher values indicate better performance.

\begin{figure*}[t]
    \centering

    \subfloat[Ego view + Request and Cooperative View]{
        \includegraphics[width=0.485\textwidth]
        {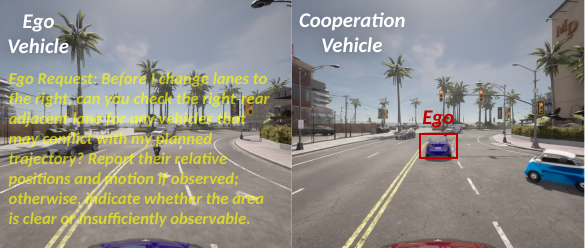}
        \label{fig:raver_q1_a}
    }
    \hfill
    \subfloat[Generic vs.\ RAVER Responses]{
        \includegraphics[width=0.485\textwidth]
        {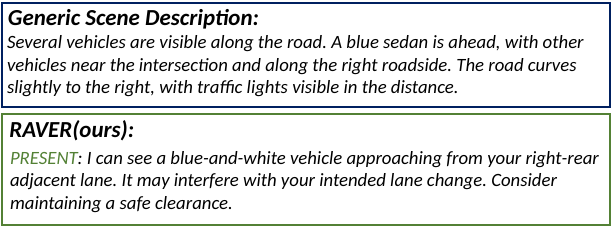}
        \label{fig:raver_q1_b}
    }
    \vspace{-6pt}

    \subfloat[Attention Map Comparison]{
        \includegraphics[width=0.485\textwidth]
        {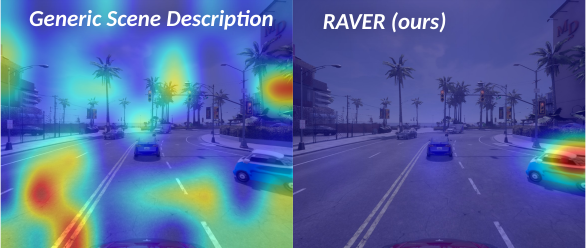}
        \label{fig:raver_q1_c}
    }
    \hfill
    \subfloat[Quantitative Comparison]{
        \begin{minipage}[b]{0.485\textwidth}
            \centering
            \includegraphics[width=0.325\linewidth]
            {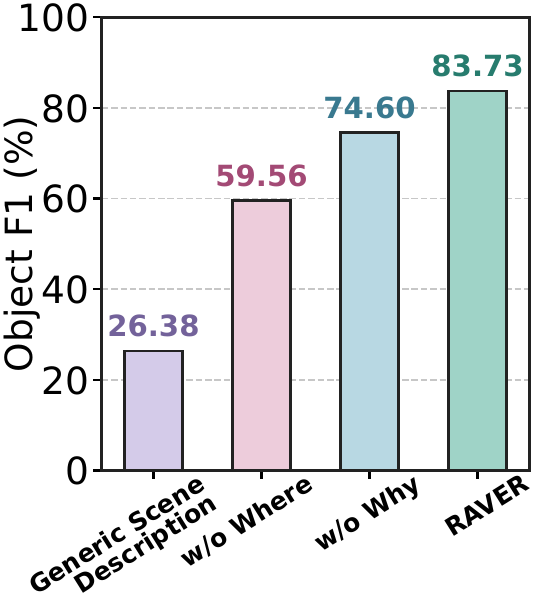}%
            \hfill
            \includegraphics[width=0.325\linewidth]
            {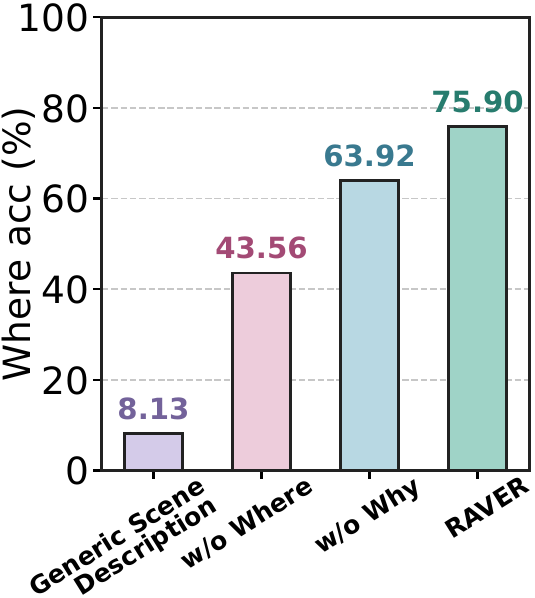}%
            \hfill
            \includegraphics[width=0.325\linewidth]
            {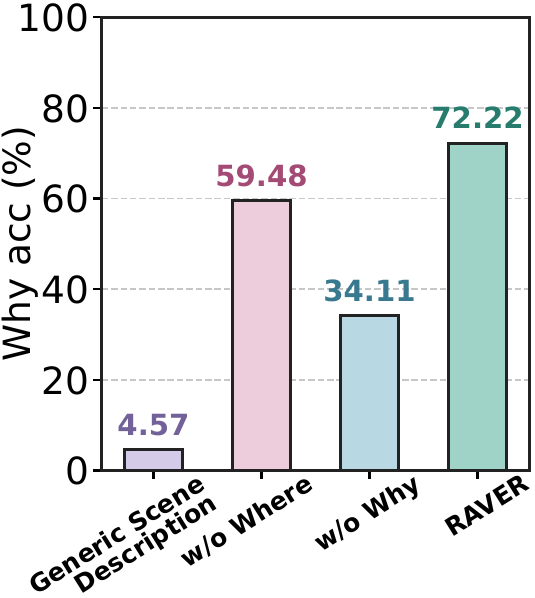}
        \end{minipage}
        \label{fig:raver_q1_d}
    }
    \vspace{-5pt}
    \caption{
        Effectiveness of request-aware visual grounding in RAVER.
        (a) An example ego request and the corresponding collaborator observation.
        (b) Response comparison between generic scene description and RAVER.
        (c) Visualization of visual attention under generic scene description and request-aware grounding.
        (d) Quantitative comparison in terms of Object F1, Where Accuracy, and Why Accuracy.
    }
    \label{fig:raver_q1}
\end{figure*}

As shown in Figure~\ref{fig:raver_q1}\subref{fig:raver_q1_d}, RAVER achieves the highest Object F1, Where Accuracy, and Why Target Accuracy of 83.73\%, 75.90\%, and 72.22\%, respectively, outperforming Generic Scene Description by 57.35\%, 67.77\%, and 67.65\%. Removing the Where constraints reduces Where Accuracy from 75.90\% to 43.56\% and Object F1 from 83.73\% to 59.56\%, highlighting the importance of spatial guidance for locating request-relevant objects. In contrast, removing the Why constraints decreases Why Target Accuracy from 72.22\% to 34.11\%, while maintaining a relatively high Object F1 of 74.60\%. This indicates that identifying traffic objects alone is insufficient to determine their relevance to the ego's planned trajectory. Figures~\ref{fig:raver_q1}\subref{fig:raver_q1_a}--\subref{fig:raver_q1_c} further provide a qualitative illustration. Given the ego request and collaborator observation in Figure~\ref{fig:raver_q1}\subref{fig:raver_q1_a}, Generic Scene Description broadly describes visible traffic objects, whereas RAVER provides a targeted response concerning the requested vehicle and its potential relevance to the ego's maneuver, as illustrated in Figure~\ref{fig:raver_q1}\subref{fig:raver_q1_b}. The attention maps in Figure~\ref{fig:raver_q1}\subref{fig:raver_q1_c} further show that RAVER concentrates visual attention around the request-relevant vehicle, while Generic Scene Description exhibits more dispersed attention across the scene. Overall, these results demonstrate that explicit \textit{What}--\textit{Where}--\textit{Why} constraints improve request-conditioned evidence grounding by guiding collaborators toward spatially and planning-relevant traffic information.

\subsubsection{RQ2: Impact of Reliability-Aware Responses on Trajectory Planning}
To answer RQ2, we evaluate how RAVER's reliability-aware responses affect trajectory planning accuracy and collision risk on VLA4CoDrive, using Qwen3 as the backbone. We vary only the evaluated collaborator's response while keeping the ego planning context, request, and other collaborator responses unchanged. First, we compare RAVER against a \textit{No Target Response} baseline that excludes the evaluated response. We then perturb correctly identified support states in three ways:
\textcircled{1} \textit{PRESENT-to-UNKNOWN}, removing supported positive evidence;
\textcircled{2} \textit{ABSENT-to-UNKNOWN}, replacing verified negative evidence with uncertainty; and
\textcircled{3} \textit{UNKNOWN-to-ABSENT}, incorrectly treating insufficient observation as confirmed absence.
We assess their impact using average L2 error (m) and collision rate (CR, \%), respectively.

\begin{figure*}[t]
    \centering
    \subfloat[{Overall Evaluation}]{
        \includegraphics[width=0.475\textwidth]
        {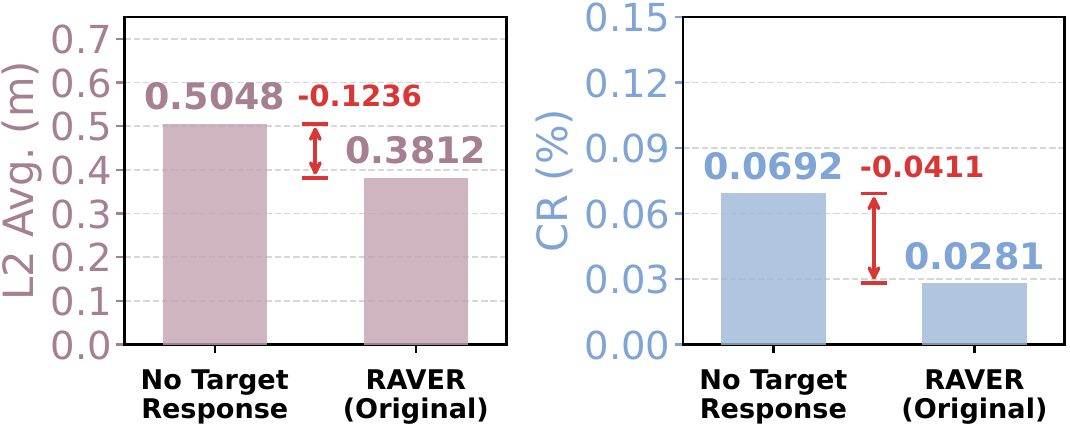}
        \label{fig:raver_overall}}
    \hspace{0.005\textwidth}
    \subfloat[{PRESENT Subset}]{
        \includegraphics[width=0.475\textwidth]
        {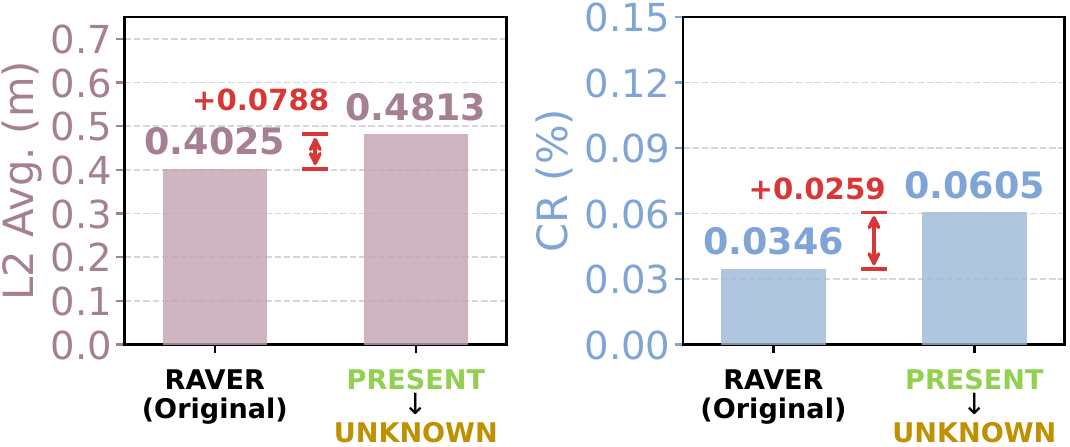}
        \label{fig:raver_present}}
    \par\vspace{-0.8em}
    \subfloat[{ABSENT Subset}]{
        \includegraphics[width=0.475\textwidth]
        {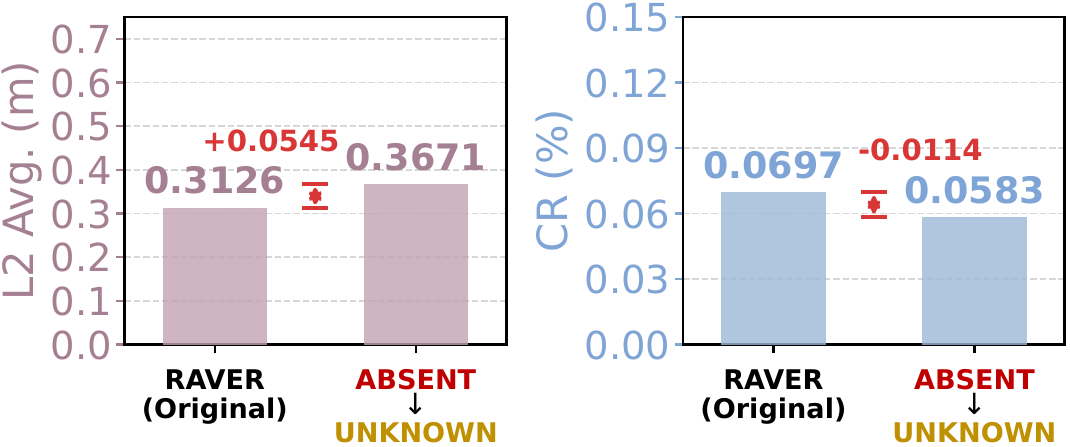}
        \label{fig:raver_absent}}
    \hspace{0.005\textwidth}
    \subfloat[{UNKNOWN Subset}]{
        \includegraphics[width=0.475\textwidth]
        {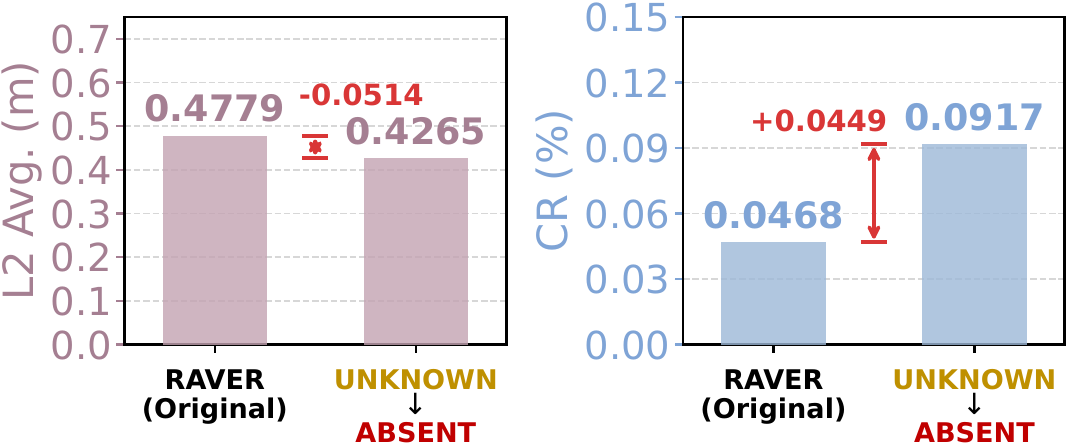}
        \label{fig:raver_unknown}}
    \caption{
        Impact of reliability-aware responses on trajectory
        planning accuracy and collision risk.}
    \label{fig:raver_q2}
\end{figure*}

\begin{figure*}[t]
    \centering
    \includegraphics[width=0.95\textwidth]{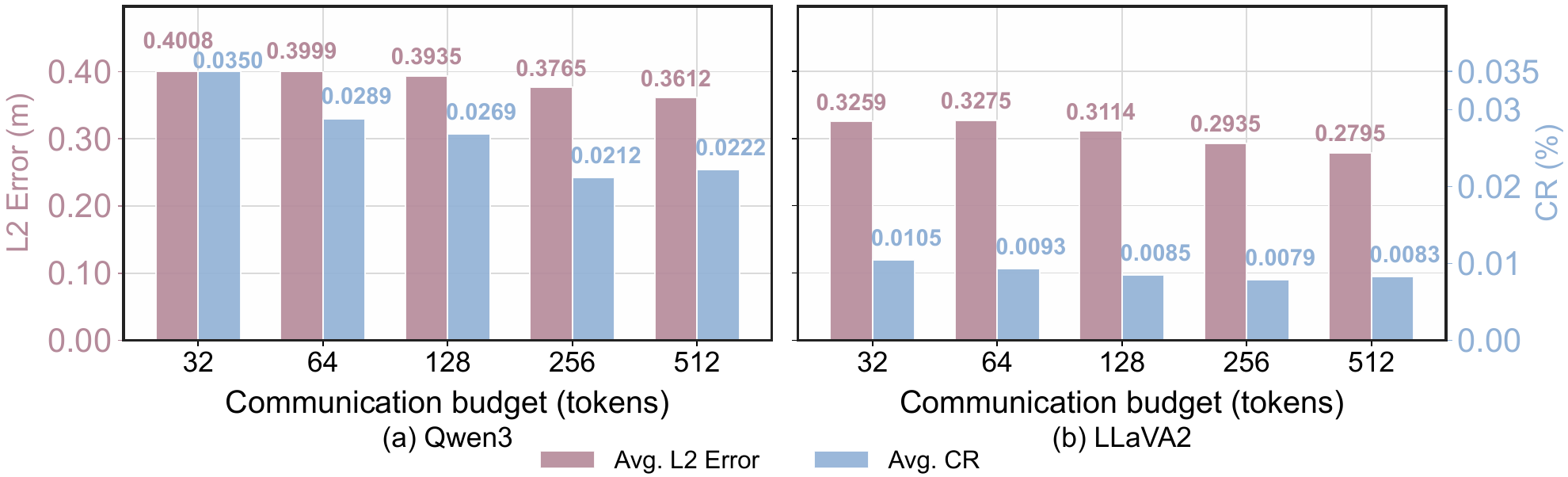}
    \caption{Impact of communication budget on the planning performance of Re$^2$CoDrive.}
    \label{fig:communication_budget}
    \vspace{-4 mm}
\end{figure*}

As shown in Figure~\ref{fig:raver_q2}\subref{fig:raver_overall}, RAVER reduces the average L2 error from 0.5048 m to 0.3812 m and the collision rate from 0.0692\% to 0.0281\% compared with No Target Response. These improvements demonstrate that RAVER's request-conditioned responses provide useful complementary evidence for improving trajectory planning accuracy and reducing collision risk. For the PRESENT subset (Figure~\ref{fig:raver_q2}\subref{fig:raver_present}), replacing visually supported positive evidence with UNKNOWN increases the L2 error from 0.4025 m to 0.4813 m and the collision rate from 0.0346\% to 0.0605\%. This indicates that discarding confirmed positive evidence can degrade both planning accuracy and safety, highlighting the importance of preserving visually supported traffic information. For the ABSENT subset (Figure~\ref{fig:raver_q2}\subref{fig:raver_absent}), replacing verified negative evidence with UNKNOWN increases the L2 error from 0.3126 m to 0.3671 m, while slightly reducing the collision rate from 0.0697\% to 0.0583\%. This suggests that losing verified negative evidence introduces unnecessary uncertainty, potentially leading to more conservative planning that reduces collision risk at the expense of trajectory accuracy. In contrast, for the UNKNOWN subset (Figure~\ref{fig:raver_q2}\subref{fig:raver_unknown}), incorrectly converting unresolved uncertainty into confirmed absence reduces the L2 error from 0.4779 m to 0.4265 m but substantially increases the collision rate from 0.0468\% to 0.0917\%. This finding shows that improved trajectory accuracy does not necessarily mean safer planning, as treating insufficient observations as confirmed absence can lead to unsafe planning decisions. Overall, these results demonstrate that RAVER's reliability-aware responses contribute to downstream trajectory planning by distinguishing supported positive evidence, verified negative evidence, and unresolved uncertainty. In particular, preserving these distinctions helps the fusion planner utilize available evidence without making unsupported assumptions about unobserved traffic conditions.

\subsection{Communication budget analysis}
\label{sec:communication_budget}
To investigate how communication constraints affect the planning performance of Re$^2$CoDrive, the communication budget is varied over $\{32, 64, 128, 256, 512\}$ tokens under both Qwen3 and LLaVA2. Here, communication budget specifies the maximum total number of tokens exchanged per planning instance, covering the ego-generated request and collaborator responses. A smaller budget restricts the amount of semantic information exchanged, whereas a larger budget allows more detailed planning-relevant evidence to be communicated. All other experimental settings remain unchanged. 

As shown in Figure~\ref{fig:communication_budget}, increasing the communication budget generally improves trajectory planning accuracy under both backbones. Specifically, the average L2 error decreases from 0.4008 m to 0.3612 m under Qwen3 and from 0.3259 m to 0.2795 m under LLaVA2 as the budget increases from 32 to 512 tokens, corresponding to reductions of 9.9\% and 14.2\%, respectively. These improvements suggest that additional communication capacity allows collaborators to provide more comprehensive evidence for ego-vehicle planning. However, the gains are not strictly monotonic, as LLaVA2 exhibits a slight increase in L2 error from 0.3259 m to 0.3275 m when the budget increases from 32 to 64 tokens. Regarding planning safety, increasing the budget from 32 to 256 tokens reduces the average CR from 0.0350\% to 0.0212\% under Qwen3 and from 0.0105\% to 0.0079\% under LLaVA2, representing reductions of 39.4\% and 24.8\%, respectively. However, further increasing the budget to 512 tokens slightly increases CR to 0.0222\% and 0.0083\%, despite achieving the lowest L2 errors. This observation suggests that additional communicated evidence does not necessarily translate into further safety improvements. Overall, Re$^2$CoDrive benefits from increased communication capacity, but the optimal budget depends on the evaluation objective: 256 tokens yields the lowest collision rates, whereas 512 tokens achieves the highest trajectory planning accuracy. Therefore, we adopt 512 tokens as the default maximum communication budget for Re$^2$CoDrive in the other experiments, as it achieves the lowest L2 error under both backbones with only a marginal increase in CR.

\begin{figure*}[t]
    \centering
    \includegraphics[width=\textwidth]{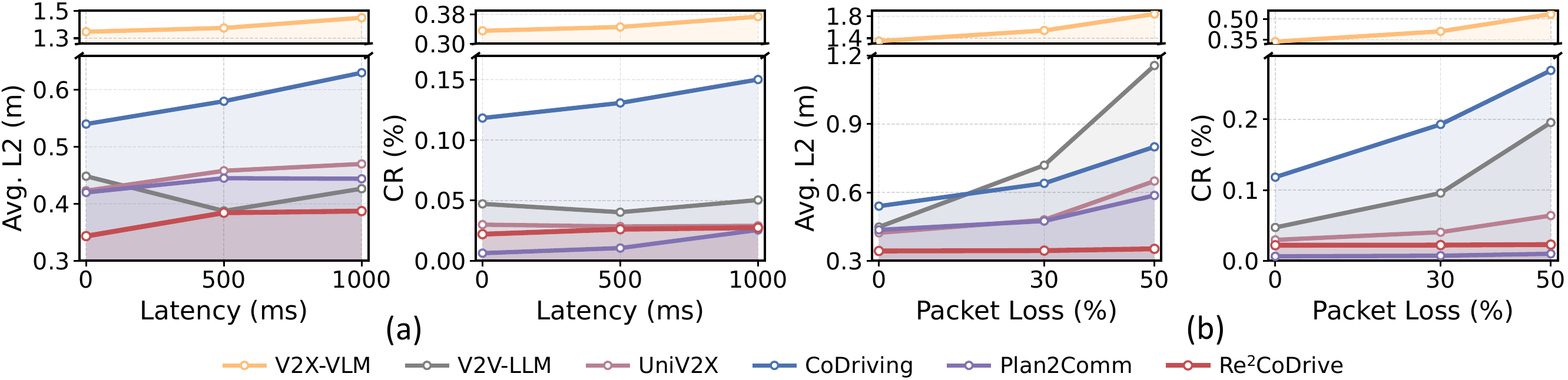}
    \caption{Robustness to collaborative information latency and packet loss on VLA4CoDrive.}
    \label{fig:system_robustness}
    \vspace{-1 mm}
\end{figure*}


\subsection{System Robustness of Re$^2$CoDrive}
\label{sec:system_robustness}
To evaluate the robustness of Re$^2$CoDrive under imperfect collaborative communication, we simulate collaborative information latency and packet loss on VLA4CoDrive and examine their effects on trajectory planning accuracy and collision risk.

\subsubsection{Robustness to Collaborative Information Latency.}
We simulate information latencies of 0, 500, and 1000 ms by combining current ego observations with historical collaborative information of corresponding ages. As shown in Figure~\ref{fig:system_robustness}(a), increasing information latency generally degrades planning performance, although the trends vary across methods. For Re$^2$CoDrive, the average L2 error increases from 0.3434 m to 0.3844 m and 0.3873 m, while CR rises from 0.0221\% to 0.0275\%. Notably, its L2 error increases only marginally beyond 500 ms. At 1000 ms, Re$^2$CoDrive achieves the lowest L2 error (0.3873 m) and the second-lowest CR (0.0275\%) among all methods, demonstrating its ability to maintain competitive planning performance with stale collaborative information.

\subsubsection{Robustness to Packet Loss.}
In this experiment, we simulate packet loss by independently dropping each collaborator's complete message at rates of 0\%, 30\%, and 50\%. All methods use identical loss patterns, with results averaged over 20 random seeds. As shown in Figure~\ref{fig:system_robustness}(b), increasing packet loss substantially degrades most baselines, whereas Re$^2$CoDrive remains relatively stable. At 50\% loss, its average L2 error increases by only 2.7\% (from 0.3434 m to 0.3528 m), while CR changes marginally from 0.0221\% to 0.0230\%. In contrast, the L2 errors of CoDriving, UniV2X, and Plan2Comm increase by 73.0\%, 67.2\%, and 34.6\%, respectively. Re$^2$CoDrive consistently achieves the lowest L2 error across all loss rates, although Plan2Comm maintains a lower CR.

Overall, these results demonstrate that Re$^2$CoDrive maintains competitive planning accuracy and low collision risk under degraded collaborative information, exhibiting particularly strong robustness to packet loss.

\subsection{Qualitative Case Studies}
\label{se:qualitative_case}

To further illustrate the end-to-end cooperative planning behavior of Re$^{2}$CoDrive, we present two representative driving scenarios involving intersection turning and interactions with vulnerable road users. These cases demonstrate how PAGER identifies planning-relevant evidence gaps, RAVER provides request-conditioned responses with explicit support states, and the ego-side fusion module incorporates the returned evidence to refine the initial trajectory. By visualizing the planning requests, collaborator responses, and resulting trajectories, we provide qualitative insights into how Re$^{2}$CoDrive supports planning decisions under different observational conditions.


\begin{figure*}[b]
    \centering
    \includegraphics[width=0.98\textwidth]{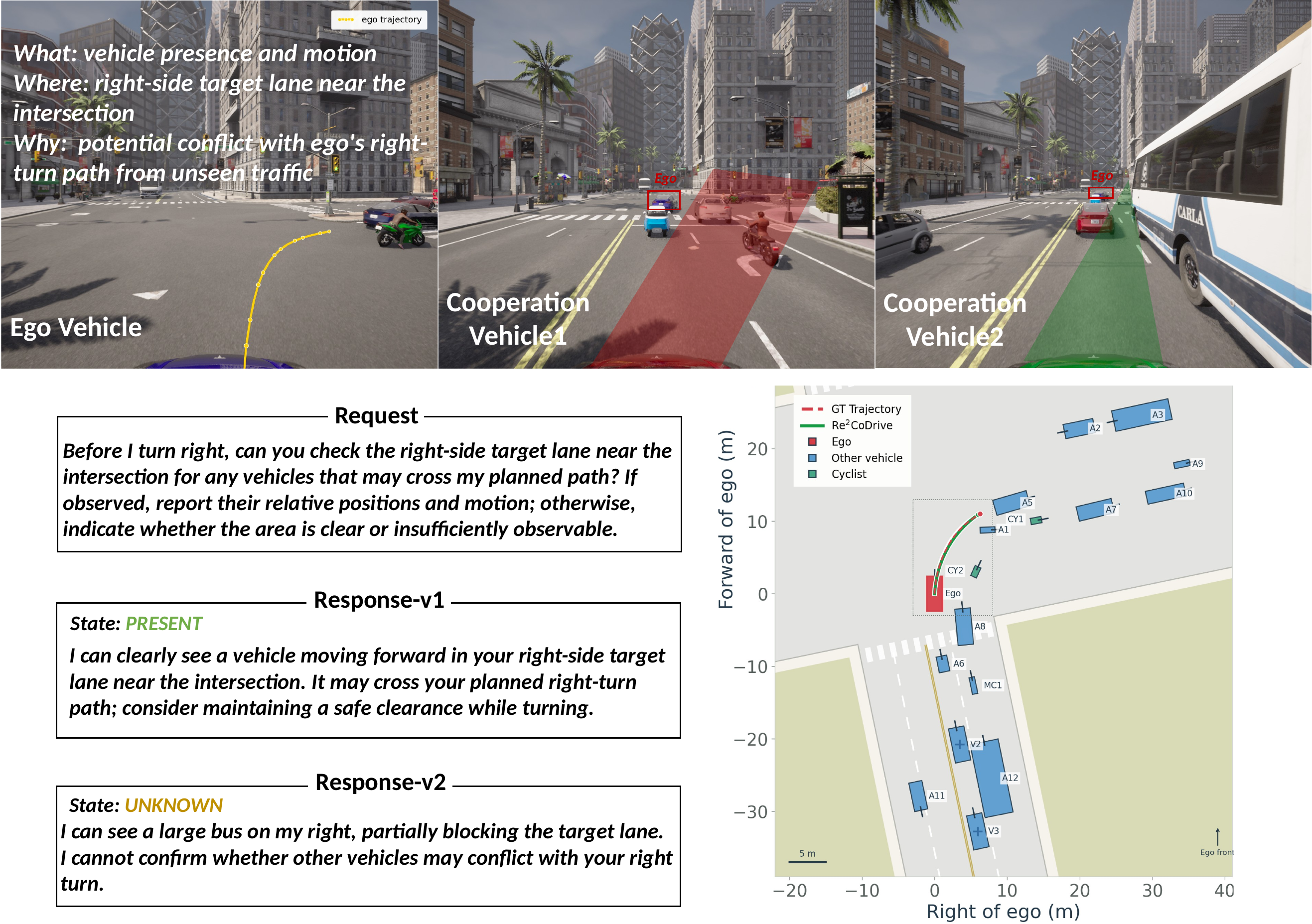}
    \caption{Multi-collaborator evidence arbitration during right-turn planning. Supported \texttt{PRESENT} evidence is retained, while uncertainty from an occluded collaborator (\texttt{UNKNOWN}) is preserved.}
    \label{fig:qual_multi_turn}
\end{figure*}

\subsubsection{Case 2: Evidence Arbitration under Heterogeneous Visibility.}
Figure~\ref{fig:qual_multi_turn} illustrates a right-turn scenario in which the ego vehicle requests evidence about vehicles that may conflict with its initial turning trajectory. Although both collaborators receive the same request, their responses differ due to heterogeneous visibility. Specifically, Collaborator vehicle1 returns \texttt{PRESENT}, identifying a vehicle whose motion may intersect the planned turning path, whereas Collaborator vehicle2 returns \texttt{UNKNOWN} because a nearby bus partially occludes its view of the target lane. Following the evidence arbitration rules in Table~\ref{tab:response_arbitration}, the fusion model retains the supported evidence from Collaborator vehicle1 while preserving uncertainty in the occluded region. The resulting cooperative trajectory closely follows the GT trajectory, illustrating how request-aware evidence arbitration supports trajectory planning under heterogeneous visibility.

\begin{figure*}[t]
    \centering
    \includegraphics[width=0.8\textwidth]{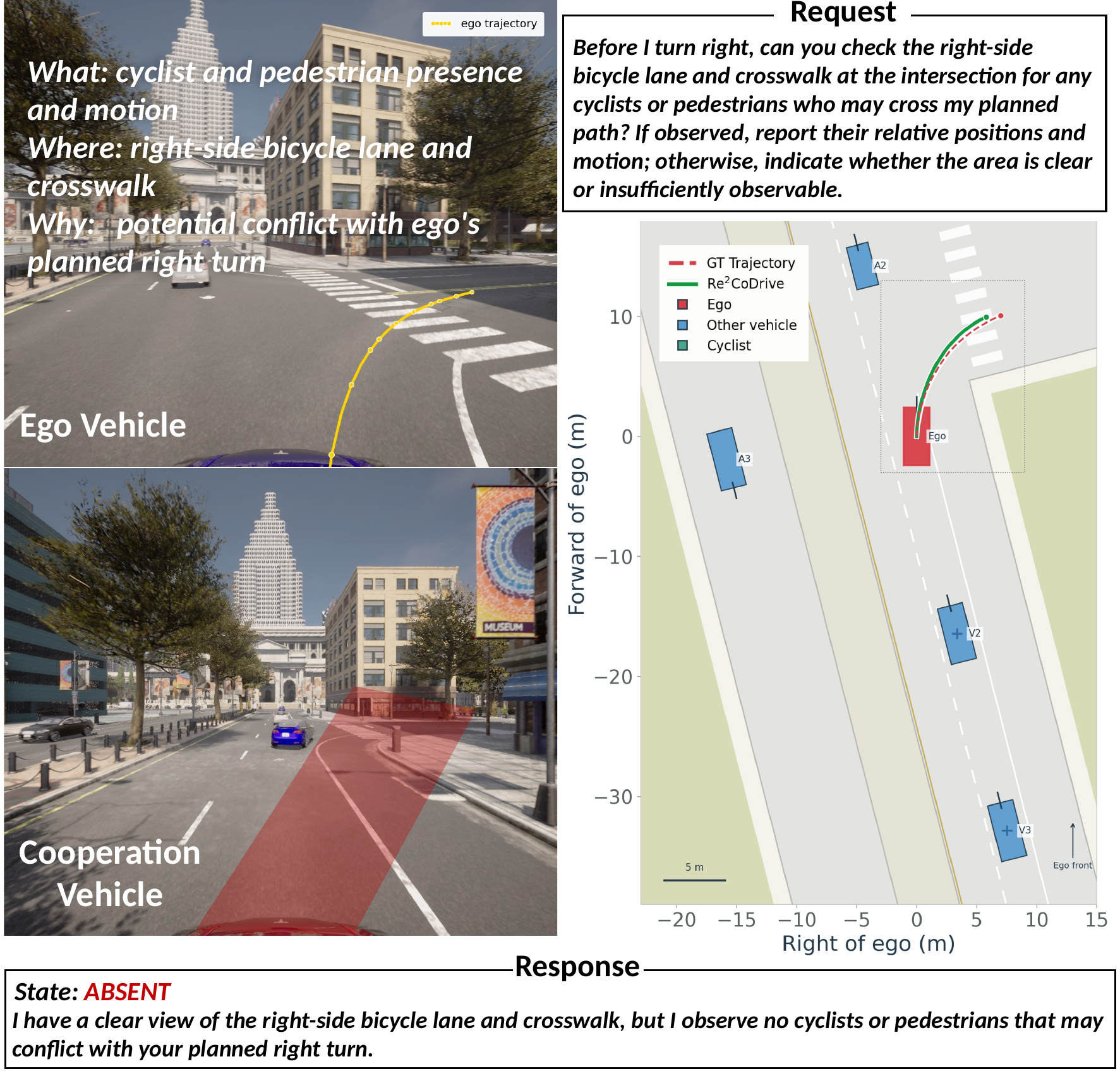}
    \caption{Reliability-aware right-turn planning with an \texttt{ABSENT} response. The collaborator verifies the absence of matching cyclists or pedestrians within the observable queried region.}
    \label{fig:qual_absent_turn}
\end{figure*}

\subsubsection{Case 3: Planning with Verified Negative Evidence.}
Figure~\ref{fig:qual_absent_turn} illustrates a right-turn scenario in which the ego vehicle lacks reliable information about cyclists or pedestrians that may intersect its initial trajectory in the right-side bicycle lane and crosswalk. To resolve this uncertainty, PAGER generates a targeted request to verify their presence and motion. Based on its clear view of the queried region, RAVER returns \texttt{ABSENT}, confirming that no matching cyclists or pedestrians are observed. Unlike \texttt{UNKNOWN}, this response provides verified negative evidence, allowing the fusion planner to reduce uncertainty about the specified potential conflicts. The resulting cooperative trajectory closely follows the GT right-turn path, demonstrating how Re$^{2}$CoDrive leverages verified absence to support trajectory planning.

\begin{figure*}[t]
    \centering

    \subfloat[{Prompt-Guided Evidence Arbitration}]{
        \includegraphics[width=0.85\textwidth]
        {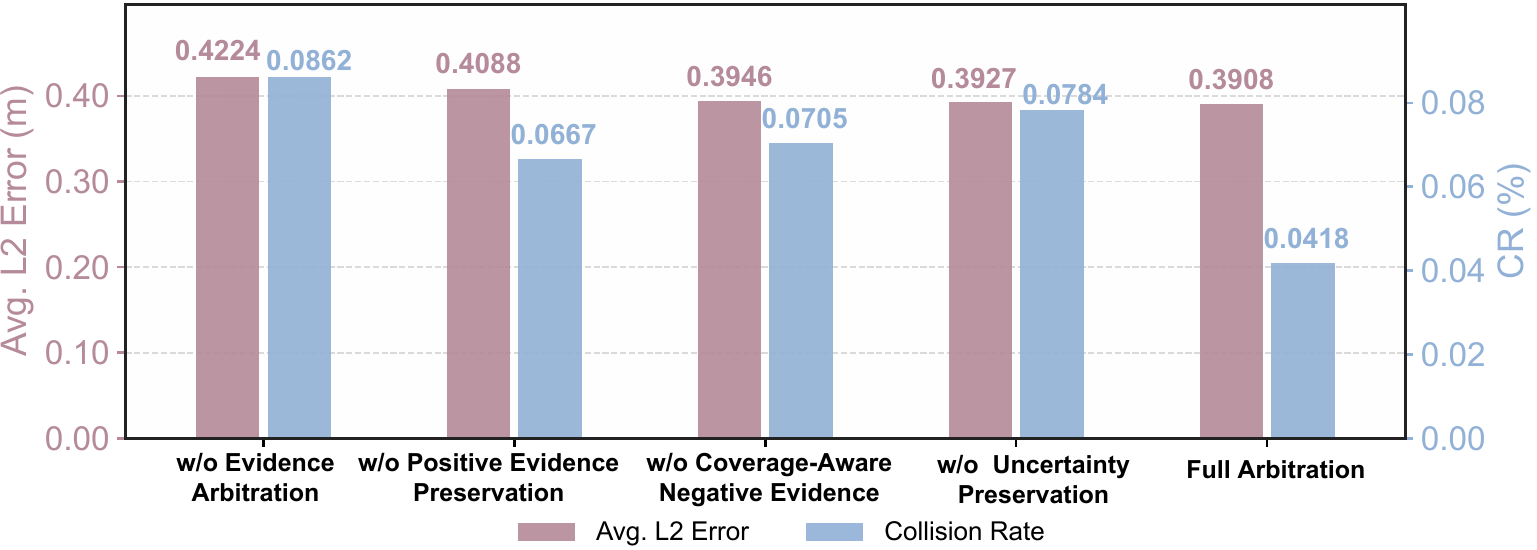}
        \label{fig:arbitration_ablation}}

    \par\vspace{-0.7 em}

    \subfloat[{Impact of Request Types}]{
        \includegraphics[width=0.34\textwidth]
        {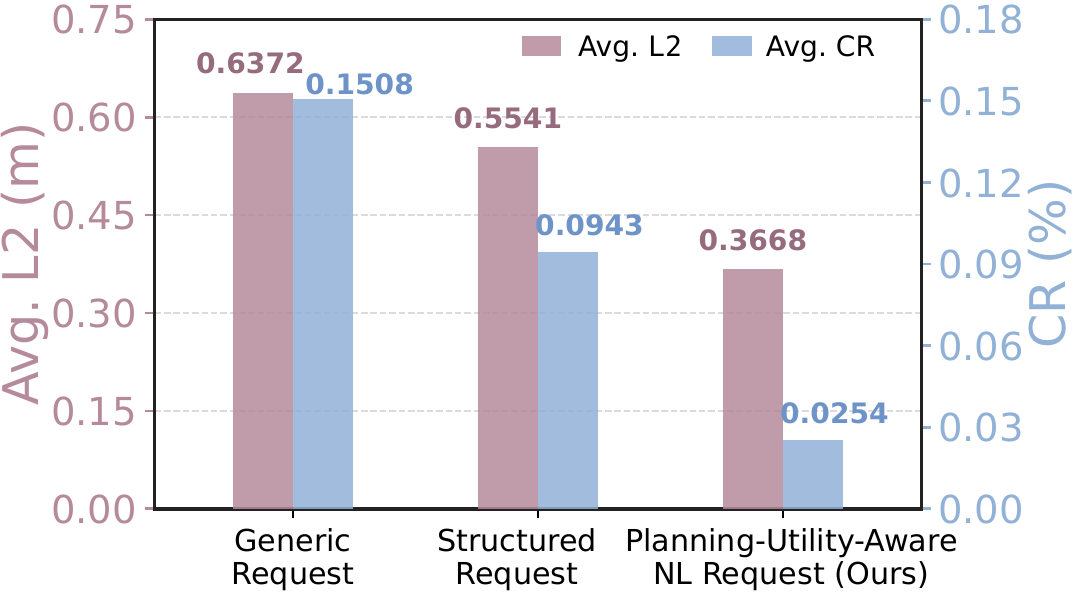}
        \label{fig:request_type_planning_performance}}
    \hspace{0.001\textwidth}
    \subfloat[{Planning-Value Prediction Accuracy}]{
        \includegraphics[width=0.30\textwidth]
        {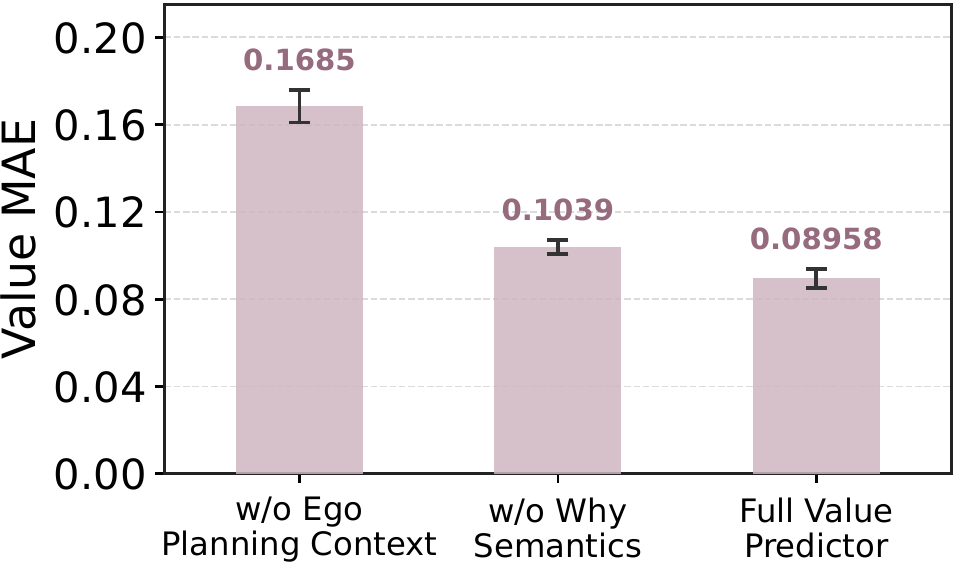}
        \label{fig:value_predictor_mae}}
    \hspace{0.005\textwidth}
    \subfloat[{Downstream Planning Performance}]{
        \includegraphics[width=0.30\textwidth]
        {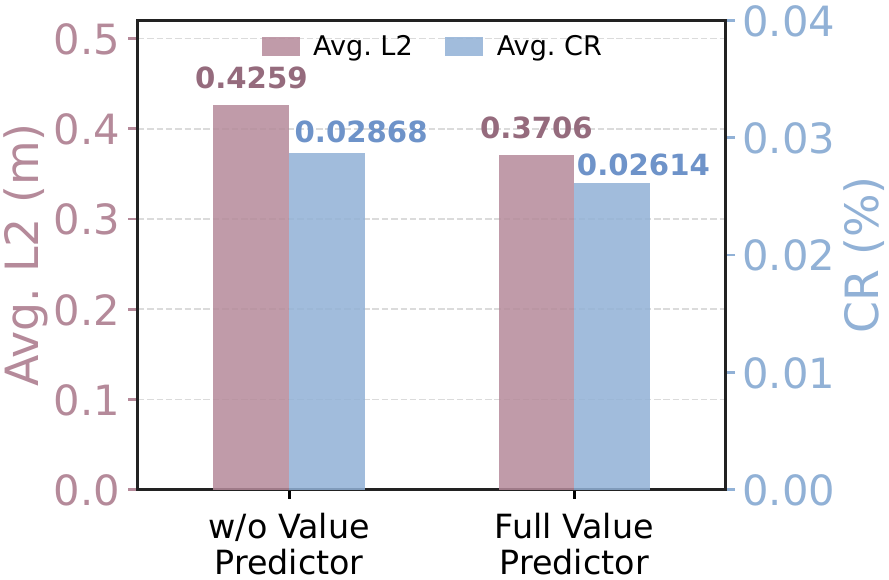}
        \label{fig:value_predictor_planning}}

    \caption{
        Ablation studies of Re$^2$CoDrive.
        (a) Effectiveness of prompt-guided evidence arbitration.
        (b) Impact of different request types on trajectory
        planning performance.
        (c) Mean absolute error (MAE) of planning-value prediction.
        (d) Impact of the planning-value predictor on average
        L2 error and collision rate (CR).
    }
    \label{fig:ablation_study}
    \vspace{-5mm}
\end{figure*}

\subsection{Ablation Study}
To further investigate the contributions of key components in Re$^2$CoDrive, we conduct three additional ablation studies on VLA4CoDrive using Qwen3 as the backbone. Related component-level ablations are also included as baselines in the PAGER and RAVER evaluations (Sections~\ref{sec:pager_evaluation} and~\ref{sec:raver_evaluation}). Each study focuses on controlled comparisons among the corresponding variants under consistent experimental settings. We evaluate downstream trajectory planning using average L2 error and collision rate (CR), and planning-value prediction accuracy using mean absolute error (MAE).

\subsubsection{Effectiveness of Prompt-Guided Evidence Arbitration}
To evaluate the effectiveness of the proposed prompt-guided evidence arbitration rules, we conduct an ablation study on multi-collaborator trajectory planning. Specifically, we consider four variants: \textcircled{1} w/o Evidence Arbitration, which removes all explicit arbitration rules; \textcircled{2} w/o Positive Evidence Preservation, which removes the guidance for retaining supported positive evidence; \textcircled{3} w/o Coverage-Aware Negative Evidence, which removes the spatial coverage constraints on verified negative evidence; and \textcircled{4} w/o Uncertainty Preservation, which removes the guidance for preserving unresolved uncertainty. We keep the ego planning context, semantic requests, and collaborator responses unchanged, varying only the corresponding arbitration rules in the fusion prompt. As shown in Figure~\ref{fig:ablation_study}\subref{fig:arbitration_ablation}, removing all arbitration rules increases the average L2 error from 0.3908 m to 0.4224 m and CR from 0.0418\% to 0.0862\%. Removing individual rules also degrades planning performance, with CR increasing to 0.0667\%, 0.0705\%, and 0.0784\% without positive evidence preservation, coverage-aware negative evidence, and uncertainty preservation, respectively. Notably, removing uncertainty preservation causes the largest CR increase among the individual ablations, despite a relatively small change in L2 error. These results suggest that the proposed arbitration rules help the fusion planner retain supported evidence, respect observational coverage, and preserve unresolved uncertainty, thereby improving trajectory planning accuracy and reducing collision risk.

\subsubsection{Impact of Request Types on Trajectory Planning}
\label{sec:request_types}
To investigate how different request types affect cooperative trajectory planning, we compare three request strategies: \textcircled{1} \textit{Generic Request}, which asks collaborators to provide general traffic information without specifying the ego vehicle's particular planning needs; \textcircled{2} \textit{Structured Request}, which directly communicates the selected planning gap through structured \textit{What}--\textit{Where}--\textit{Why} fields; and \textcircled{3} \textit{Planning-Utility-Aware NL Request (Ours)}, which expresses the selected gap as a targeted natural language request. We keep the remaining request--response--planning pipeline unchanged and evaluate downstream planning performance using average L2 error and CR.  As shown in Figure~\ref{fig:ablation_study}\subref{fig:request_type_planning_performance}, the proposed NL Request achieves the lowest L2 error of 0.3668 m and CR of 0.0254\%, outperforming both Generic Request (0.6372 m, 0.1508\%) and Structured Request (0.5541 m, 0.0943\%). Compared with Generic Request, our method reduces L2 error and CR by 42.4\% and 83.2\%, respectively. Moreover, its improvements over Structured Request indicate that explicitly conveying the selected planning gap through a targeted NL request is more effective than directly transmitting structured fields. These results demonstrate that planning-utility-aware request formulation helps collaborators provide more actionable evidence for ego trajectory planning.

\subsubsection{Effectiveness of the Planning-Value Predictor}
\label{sec:value_predictor}
To evaluate the effectiveness of PAGER's planning-value predictor, we conduct two complementary experiments. First, we assess planning-value prediction accuracy using mean absolute error (MAE) between predicted and GT planning values obtained through offline counterfactual planning, with lower MAE indicating higher prediction accuracy. We compare the full predictor with two variants: \textcircled{1} \textit{w/o Ego Planning Context}, which excludes the ego planning context, and \textcircled{2} \textit{w/o Why Semantics}, which removes the interaction semantics from candidate gaps. Second, we examine the predictor's contribution to downstream trajectory planning by comparing the full PAGER with a \textit{w/o Value Predictor} variant, equivalent to the Existence-Only selection strategy in Section~\ref{sec:pager_effectiveness}, which selects candidate gaps solely based on their predicted existence confidence. Both configurations share the same candidate gaps and downstream request--response--planning pipeline, differing only in the gap selection strategy. As shown in Figure~\ref{fig:ablation_study}\subref{fig:value_predictor_mae}, the full value predictor achieves the lowest MAE of 0.08958, compared with 0.1685 and 0.1039 for the variants without ego planning context and why semantics, respectively. These results indicate that both ego planning context and explicit interaction semantics contribute to accurate planning-value estimation. Furthermore, Figure~\ref{fig:ablation_study}\subref{fig:value_predictor_planning}
shows that incorporating the value predictor reduces the average L2 error from 0.4259 m to 0.3706 m (13.0\%) and CR from 0.02868\% to 0.02614\% (8.9\%). These improvements demonstrate that the planning-value predictor facilitates more effective evidence selection, thereby improving downstream trajectory planning accuracy and reducing collision risk.


\section{Conclusion}
In this paper, we presented Re$^2$CoDrive, a planning-utility-aware semantic request--response framework that shifts cooperative driving from proxy-based information sharing toward targeted evidence acquisition guided by the ego vehicle's planning utility. The central insight is that information appearing relevant to a planned trajectory does not necessarily provide meaningful planning benefits. Building on this insight, Re$^2$CoDrive enables the ego vehicle to identify missing planning evidence, prioritize it according to predicted planning utility, and actively request targeted information from surrounding vehicles. Through request-conditioned visual grounding, reliability-aware responses, and ego-side evidence arbitration, the acquired information is further translated into evidence-supported trajectory refinement. Extensive experiments on VLA4CoDrive with two MLLM backbones demonstrate that Re$^2$CoDrive reduces average L2 planning error by 8.0--14.0\% and communication overhead by over 90\% compared with the strongest cooperative baseline, requiring only approximately 2.4 KB per planning instance. These findings highlight the potential of shifting cooperative communication from exchanging broadly relevant information to acquiring planning-valuable evidence, offering a promising direction for communication-efficient and planning-oriented cooperative autonomous driving.

\bibliographystyle{ACM-Reference-Format}
\bibliography{references}

@String{Computing = "Computing" }

@String{Computer = "{IEEE} Computer" }

@String{Springer = "Springer-Verlag" }

@article{liu2025toward,
  title={Toward collaborative autonomous driving: Simulation platform and end-to-end system},
  author={Liu, Genjia and Hu, Yue and Xu, Chenxin and Mao, Weibo and Ge, Junhao and Huang, Zhengxiang and Lu, Yifan and Xu, Yinda and Xia, Junkai and Wang, Yafei and others},
  journal={IEEE transactions on pattern analysis and machine intelligence},
  volume={47},
  number={8},
  pages={6566--6584},
  year={2025},
  publisher={IEEE}
}

@article{xie2024towards,
  title={Towards communication-efficient cooperative perception via planning-oriented feature sharing},
  author={Xie, Qi and Zhou, Xiaobo and Hong, Tianyu and Hu, Wenkai and Qu, Wenyu and Qiu, Tie},
  journal={IEEE Transactions on Mobile Computing},
  volume={24},
  number={4},
  pages={2551--2563},
  year={2024},
  publisher={IEEE}
}

@inproceedings{zhu2026blindmap,
  title={BlindMap: Explicit Blind-Area Prediction and Request-Free Communication for Efficient Cooperative Perception},
  author={Zhu, Zhenhan and Jiang, Yihang and Zhao, Yanchao},
  booktitle={IEEE INFOCOM 2026-IEEE Conference on Computer Communications},
  pages={1--10},
  year={2026},
  organization={IEEE}
}

@ARTICLE{chiu2026v2vllm,
  title={V2V-LLM: Vehicle-to-Vehicle Cooperative Autonomous Driving with Multimodal Large Language Models},
  author={Chiu, Hsu-kuang and Hachiuma, Ryo and Wang, Chien-Yi and Smith, Stephen F. and Wang, Yu-Chiang Frank and Chen, Min-Hung},
  journal={IEEE International Conference on Robotics and Automation (ICRA)},
  year={2026}
}

@article{you2026v2x,
  title={V2x-vlm: End-to-end v2x cooperative autonomous driving through large vision-language models},
  author={You, Junwei and Jiang, Zhuoyu and Huang, Zilin and Shi, Haotian and Gan, Rui and Wu, Keshu and Cheng, Xi and Li, Xiaopeng and Ran, Bin},
  journal={Transportation Research Part C: Emerging Technologies},
  volume={183},
  pages={105457},
  year={2026},
  publisher={Elsevier}
}

@techreport{wang2019target,
  title={Target crash population for crash avoidance technologies in passenger vehicles},
  author={Wang, Jing-Shiarn},
  year={2019}
}

@inproceedings{hu2023planning,
  title={Planning-oriented autonomous driving},
  author={Hu, Yihan and Yang, Jiazhi and Chen, Li and Li, Keyu and Sima, Chonghao and Zhu, Xizhou and Chai, Siqi and Du, Senyao and Lin, Tianwei and Wang, Wenhai and others},
  booktitle={2023 IEEE/CVF Conference on Computer Vision and Pattern Recognition (CVPR)},
  pages={17853--17862},
  year={2023},
  organization={IEEE}
}

@inproceedings{jiang2023vad,
  title={Vad: Vectorized scene representation for efficient autonomous driving},
  author={Jiang, Bo and Chen, Shaoyu and Xu, Qing and Liao, Bencheng and Chen, Jiajie and Zhou, Helong and Zhang, Qian and Liu, Wenyu and Huang, Chang and Wang, Xinggang},
  booktitle={2023 IEEE/CVF International Conference on Computer Vision (ICCV)},
  pages={8306--8316},
  year={2023},
  organization={IEEE}
}

@inproceedings{hou2026bevcooper,
  title={BEVCooper: Accurate and Communication-Efficient Bird’s-Eye-View Perception in Vehicular Networks},
  author={Hou, Jiawei and Yang, Peng and Dai, Xiangxiang and Liu, Mingliu and Zhou, Conghao},
  booktitle={IEEE INFOCOM 2026-IEEE Conference on Computer Communications},
  pages={1--10},
  year={2026},
  organization={IEEE}
}

@article{chitta2022transfuser,
  title={Transfuser: Imitation with transformer-based sensor fusion for autonomous driving},
  author={Chitta, Kashyap and Prakash, Aditya and Jaeger, Bernhard and Yu, Zehao and Renz, Katrin and Geiger, Andreas},
  journal={IEEE transactions on pattern analysis and machine intelligence},
  volume={45},
  number={11},
  pages={12878--12895},
  year={2022},
  publisher={IEEE}
}

@article{chen2024end,
  title={End-to-end autonomous driving: Challenges and frontiers},
  author={Chen, Li and Wu, Penghao and Chitta, Kashyap and Jaeger, Bernhard and Geiger, Andreas and Li, Hongyang},
  journal={IEEE Transactions on Pattern Analysis and Machine Intelligence},
  volume={46},
  number={12},
  pages={10164--10183},
  year={2024},
  publisher={IEEE}
}

@inproceedings{wang2020v2vnet,
  title={V2vnet: Vehicle-to-vehicle communication for joint perception and prediction},
  author={Wang, Tsun-Hsuan and Manivasagam, Sivabalan and Liang, Ming and Yang, Bin and Zeng, Wenyuan and Urtasun, Raquel},
  booktitle={European conference on computer vision},
  pages={605--621},
  year={2020},
  organization={Springer}
}

@inproceedings{zimmer2024tumtraf,
  title={Tumtraf v2x cooperative perception dataset},
  author={Zimmer, Walter and Wardana, Gerhard Arya and Sritharan, Suren and Zhou, Xingcheng and Song, Rui and Knoll, Alois C},
  booktitle={2024 IEEE/CVF Conference on Computer Vision and Pattern Recognition (CVPR)},
  pages={22668--22677},
  year={2024},
  organization={IEEE}
}

@inproceedings{hao2024rcooper,
  title={Rcooper: A real-world large-scale dataset for roadside cooperative perception},
  author={Hao, Ruiyang and Fan, Siqi and Dai, Yingru and Zhang, Zhenlin and Li, Chenxi and Wang, Yuntian and Yu, Haibao and Yang, Wenxian and Yuan, Jirui and Nie, Zaiqing},
  booktitle={2024 IEEE/CVF Conference on Computer Vision and Pattern Recognition (CVPR)},
  pages={22347--22357},
  year={2024},
  organization={IEEE}
}

@article{xu2024v2x,
  title={V2x-vitv2: Improved vision transformers for vehicle-to-everything cooperative perception},
  author={Xu, Runsheng and Chen, Chia-Ju and Tu, Zhengzhong and Yang, Ming-Hsuan},
  journal={IEEE transactions on pattern analysis and machine intelligence},
  volume={47},
  number={1},
  pages={650--662},
  year={2024},
  publisher={IEEE}
}

@article{hu2022where2comm,
  title={Where2comm: Communication-efficient collaborative perception via spatial confidence maps},
  author={Hu, Yue and Fang, Shaoheng and Lei, Zixing and Zhong, Yiqi and Chen, Siheng},
  journal={Advances in neural information processing systems},
  volume={35},
  pages={4874--4886},
  year={2022}
}

@inproceedings{chen2019f,
  title={F-cooper: Feature based cooperative perception for autonomous vehicle edge computing system using 3D point clouds},
  author={Chen, Qi and Ma, Xu and Tang, Sihai and Guo, Jingda and Yang, Qing and Fu, Song},
  booktitle={Proceedings of the 4th ACM/IEEE Symposium on Edge Computing},
  pages={88--100},
  year={2019}
}

@inproceedings{liu2020when2com,
  title={When2com: Multi-agent perception via communication graph grouping},
  author={Liu, Yen-Cheng and Tian, Junjiao and Glaser, Nathaniel and Kira, Zsolt},
  booktitle={2020 IEEE/CVF Conference on Computer Vision and Pattern Recognition (CVPR)},
  pages={4105--4114},
  year={2020},
  organization={IEEE}
}

@inproceedings{boroujeni2026vla4codrive,
  title={VLA4CoDrive: Vision-Language-Action Dataset for Cooperative Autonomous Driving},
  author={Boroujeni, Sayed Pedram Haeri and Razi, Abolfazl},
  booktitle={Proceedings of the IEEE/CVF Winter Conference on Applications of Computer Vision},
  pages={1789--1799},
  year={2026}
}

@article{bai2025qwen3,
  title={Qwen3-vl technical report},
  author={Bai, Shuai and Cai, Yuxuan and Chen, Ruizhe and Chen, Keqin and Chen, Xionghui and Cheng, Zesen and Deng, Lianghao and Ding, Wei and Gao, Chang and Ge, Chunjiang and others},
  journal={arXiv preprint arXiv:2511.21631},
  year={2025}
}

@article{an2026llava,
  title={Llava-onevision-2: Towards next-generation perceptual intelligence},
  author={An, Xiang and Xie, Yin and Tang, Feilong and Yan, Yunyao and Tan, Huajie and Zhu, Didi and Chen, Changrui and Zhao, Xiuwei and Qin, Bin and Yang, Kaicheng and others},
  journal={arXiv preprint arXiv:2605.25979},
  year={2026}
}

@inproceedings{yu2025end,
  title={End-to-end autonomous driving through v2x cooperation},
  author={Yu, Haibao and Yang, Wenxian and Zhong, Jiaru and Yang, Zhenwei and Fan, Siqi and Luo, Ping and Nie, Zaiqing},
  booktitle={Proceedings of the AAAI Conference on Artificial Intelligence},
  volume={39},
  number={9},
  pages={9598--9606},
  year={2025}
}

@article{caffagni2024revolution,
  title={The revolution of multimodal large language models: A survey},
  author={Caffagni, Davide and Cocchi, Federico and Barsellotti, Luca and Moratelli, Nicholas and Sarto, Sara and Baraldi, Lorenzo and Cornia, Marcella and Cucchiara, Rita},
  journal={Findings of the association for computational linguistics: ACL 2024},
  pages={13590--13618},
  year={2024}
}

@inproceedings{zhang2025cross,
  title={Cross-modal information flow in multimodal large language models},
  author={Zhang, Zhi and Yadav, Srishti and Han, Fengze and Shutova, Ekaterina},
  booktitle={2025 IEEE/CVF Conference on Computer Vision and Pattern Recognition (CVPR)},
  pages={19781--19791},
  year={2025},
  organization={IEEE}
}

@inproceedings{sima2024drivelm,
  title={Drivelm: Driving with graph visual question answering},
  author={Sima, Chonghao and Renz, Katrin and Chitta, Kashyap and Chen, Li and Zhang, Hanxue and Xie, Chengen and Bei{\ss}wenger, Jens and Luo, Ping and Geiger, Andreas and Li, Hongyang},
  booktitle={European conference on computer vision},
  pages={256--274},
  year={2024},
  organization={Springer}
}

@article{xu2024drivegpt4,
  title={Drivegpt4: Interpretable end-to-end autonomous driving via large language model},
  author={Xu, Zhenhua and Zhang, Yujia and Xie, Enze and Zhao, Zhen and Guo, Yong and Wong, Kwan-Yee K and Li, Zhenguo and Zhao, Hengshuang},
  journal={IEEE Robotics and Automation Letters},
  volume={9},
  number={10},
  pages={8186--8193},
  year={2024},
  publisher={IEEE}
}

@article{tian2024drivevlm,
  title={Drivevlm: The convergence of autonomous driving and large vision-language models},
  author={Tian, Xiaoyu and Gu, Junru and Li, Bailin and Liu, Yicheng and Wang, Yang and Zhao, Zhiyong and Zhan, Kun and Jia, Peng and Lang, Xianpeng and Zhao, Hang},
  journal={arXiv preprint arXiv:2402.12289},
  year={2024}
}

@inproceedings{shao2024lmdrive,
  title={Lmdrive: Closed-loop end-to-end driving with large language models},
  author={Shao, Hao and Hu, Yuxuan and Wang, Letian and Song, Guanglu and Waslander, Steven L and Liu, Yu and Li, Hongsheng},
  booktitle={2024 IEEE/CVF Conference on Computer Vision and Pattern Recognition (CVPR)},
  pages={15120--15130},
  year={2024},
  organization={IEEE}
}

@article{bae2025social,
  title={Social reasoning-aware trajectory prediction via multimodal language model},
  author={Bae, Inhwan and Lee, Junoh and Jeon, Hae-Gon},
  journal={IEEE transactions on pattern analysis and machine intelligence},
  volume={48},
  number={6},
  pages={6035--6052},
  year={2025},
  publisher={IEEE}
}

@article{hallgarten2025routellm,
  title={RouteLLM: A Large Language Model with native route context understanding to enable context-aware reasoning},
  author={Hallgarten, Philipp and Hallitschke, Verena Jasmin and Kasneci, Enkelejda and Beigl, Michael and Grosse-Puppendahl, Tobias},
  journal={Proceedings of the ACM on Interactive, Mobile, Wearable and Ubiquitous Technologies},
  volume={9},
  number={3},
  pages={1--34},
  year={2025},
  publisher={ACM New York, NY, USA}
}

@inproceedings{wang2025embodied,
  title={Embodied scene understanding for vision language models via metavqa},
  author={Wang, Weizhen and Duan, Chenda and Peng, Zhenghao and Liu, Yuxin and Zhou, Bolei},
  booktitle={2025 IEEE/CVF Conference on Computer Vision and Pattern Recognition (CVPR)},
  pages={22453--22464},
  year={2025},
  organization={IEEE}
}

@inproceedings{park2025nuplanqa,
  title={Nuplanqa: A large-scale dataset and benchmark for multi-view driving scene understanding in multi-modal large language models},
  author={Park, Sung-Yeon and Cui, Can and Ma, Yunsheng and Moradipari, Ahmadreza and Gupta, Rohit and Han, Kyungtae and Wang, Ziran},
  booktitle={2025 IEEE/CVF International Conference on Computer Vision (ICCV)},
  pages={8066--8076},
  year={2025},
  organization={IEEE}
}

@inproceedings{zhang2025mpdrive,
  title={Mpdrive: Improving spatial understanding with marker-based prompt learning for autonomous driving},
  author={Zhang, Zhiyuan and Li, Xiaofan and Xu, Zhihao and Peng, Wenjie and Zhou, Zijian and Shi, Miaojing and Huang, Shuangping},
  booktitle={2025 IEEE/CVF Conference on Computer Vision and Pattern Recognition (CVPR)},
  pages={12089--12099},
  year={2025},
  organization={IEEE}
}

@article{arnold2020cooperative,
  title={Cooperative perception for 3D object detection in driving scenarios using infrastructure sensors},
  author={Arnold, Eduardo and Dianati, Mehrdad and De Temple, Robert and Fallah, Saber},
  journal={IEEE Transactions on Intelligent Transportation Systems},
  volume={23},
  number={3},
  pages={1852--1864},
  year={2020},
  publisher={IEEE}
}

@inproceedings{chen2019cooper,
  title={Cooper: Cooperative perception for connected autonomous vehicles based on 3d point clouds},
  author={Chen, Qi and Tang, Sihai and Yang, Qing and Fu, Song},
  booktitle={2019 IEEE 39th International Conference on distributed computing systems (ICDCS)},
  pages={514--524},
  year={2019},
  organization={IEEE}
}

@article{han2026colc,
  title={CoLC: Communication-Efficient Collaborative Perception with LiDAR Completion},
  author={Han, Yushan and Zhang, Hui and Xia, Qiming and Jin, Yi and Li, Yidong},
  journal={arXiv preprint arXiv:2603.00682},
  year={2026}
}

@inproceedings{shi2022vips,
  title={VIPS: Real-time perception fusion for infrastructure-assisted autonomous driving},
  author={Shi, Shuyao and Cui, Jiahe and Jiang, Zhehao and Yan, Zhenyu and Xing, Guoliang and Niu, Jianwei and Ouyang, Zhenchao},
  booktitle={Proceedings of the 28th annual international conference on mobile computing and networking},
  pages={133--146},
  year={2022}
}

@inproceedings{song2026unimm,
  title={UniMM-V2X: MoE-Enhanced Multi-Level Fusion for End-to-End Cooperative Autonomous Driving},
  author={Song, Ziyi and Xia, Chen and Wang, Chenbing and Yu, Haibao and Zhou, Sheng and Niu, Zhisheng},
  booktitle={Proceedings of the AAAI Conference on Artificial Intelligence},
  volume={40},
  number={11},
  pages={9135--9143},
  year={2026}
}

@inproceedings{cui2022coopernaut,
  title={Coopernaut: End-to-end driving with cooperative perception for networked vehicles},
  author={Cui, Jiaxun and Qiu, Hang and Chen, Dian and Stone, Peter and Zhu, Yuke},
  booktitle={2022 IEEE/CVF Conference on Computer Vision and Pattern Recognition (CVPR)},
  pages={17231--17241},
  year={2022},
  organization={IEEE}
}

@inproceedings{song2026dh,
  title={DH-VLM: Dual-Horizon Cooperative Latent Reasoning for Autonomous Driving},
  author={Song, Ziyi and Xia, Chen and Yu, Hang and Zhou, Sheng and Niu, Zhisheng},
  booktitle={European Conference on Computer Vision},
  pages={206--224},
  year={2026},
  organization={Springer}
}

@inproceedings{dosovitskiy2017carla,
  title={CARLA: An open urban driving simulator},
  author={Dosovitskiy, Alexey and Ros, German and Codevilla, Felipe and Lopez, Antonio and Koltun, Vladlen},
  booktitle={Conference on robot learning},
  pages={1--16},
  year={2017},
  organization={PMLR}
}

@inproceedings{xu2023v2v4real,
  title={V2v4real: A real-world large-scale dataset for vehicle-to-vehicle cooperative perception},
  author={Xu, Runsheng and Xia, Xin and Li, Jinlong and Li, Hanzhao and Zhang, Shuo and Tu, Zhengzhong and Meng, Zonglin and Xiang, Hao and Dong, Xiaoyu and Song, Rui and others},
  booktitle={2023 IEEE/CVF Conference on Computer Vision and Pattern Recognition (CVPR)},
  pages={13712--13722},
  year={2023},
  organization={IEEE}
}

@inproceedings{xiang2023hm,
  title={HM-ViT: Hetero-modal vehicle-to-vehicle cooperative perception with vision transformer},
  author={Xiang, Hao and Xu, Runsheng and Ma, Jiaqi},
  booktitle={2023 IEEE/CVF International Conference on Computer Vision (ICCV)},
  pages={284--295},
  year={2023},
  organization={IEEE}
}

@article{liang2025fullperception,
  title={FullPerception: Network-level collaborative perception for eliminating vehicular blind spots},
  author={Liang, Lin and Luo, Guiyang and Lin, Yijing and Deng, Lei and Cheng, Nan and Yuan, Quan and Li, Jinglin and Niyato, Dusit},
  journal={IEEE Transactions on Mobile Computing},
  year={2025},
  publisher={IEEE}
}

@article{liu2026occlusion,
  title={An Occlusion-Aware Decision-Making Framework with Cooperative Active Perception for Connected Automated Vehicles in Unsignalized Intersections},
  author={Liu, Haoji and Wang, Junmin},
  journal={IEEE Internet of Things Journal},
  year={2026},
  publisher={IEEE}
}

@inproceedings{song2025don,
  title={Don’t shake the wheel: Momentum-aware planning in end-to-end autonomous driving},
  author={Song, Ziying and Jia, Caiyan and Liu, Lin and Pan, Hongyu and Zhang, Yongchang and Wang, Junming and Zhang, Xingyu and Xu, Shaoqing and Yang, Lei and Luo, Yadan},
  booktitle={2025 IEEE/CVF Conference on Computer Vision and Pattern Recognition (CVPR)},
  pages={22432--22441},
  year={2025},
  organization={IEEE}
}

@article{tao2024enhancing,
  title={Enhancing Autonomous Vehicles' Situational Awareness with Dynamic Maps: Cooperative Prediction on Edge, Cloud and Vehicle},
  author={Tao, Lu and Watanabe, Yousuke and Takeuchi, Ryosuke and Kusayama, Shinichi and Yamada, Shunya and Takada, Hiroaki},
  journal={IEEE Transactions on Intelligent Vehicles},
  year={2024},
  publisher={IEEE}
}

@article{huang2025vehicle,
  title={Vehicle-to-everything cooperative perception for autonomous driving},
  author={Huang, Tao and Liu, Jianan and Zhou, Xi and Nguyen, Dinh C and Azghadi, Mostafa Rahimi and Xia, Yuxuan and Han, Qing-Long and Sun, Sumei},
  journal={Proceedings of the IEEE},
  year={2025},
  publisher={IEEE}
}

@inproceedings{yu2022dair,
  title={Dair-v2x: A large-scale dataset for vehicle-infrastructure cooperative 3d object detection},
  author={Yu, Haibao and Luo, Yizhen and Shu, Mao and Huo, Yiyi and Yang, Zebang and Shi, Yifeng and Guo, Zhenglong and Li, Hanyu and Hu, Xing and Yuan, Jirui and others},
  booktitle={2022 IEEE/CVF Conference on Computer Vision and Pattern Recognition (CVPR)},
  pages={21329--21338},
  year={2022},
  organization={IEEE}
}

@article{hu2021lora,
  title={Lora: Low-rank adaptation of large language models},
  author={Hu, Edward J and Shen, Yelong and Wallis, Phillip and Allen-Zhu, Zeyuan and Li, Yuanzhi and Wang, Shean and Wang, Lu and Chen, Weizhu},
  journal={arXiv preprint arXiv:2106.09685},
  year={2021}
}

@inproceedings{girshick2015fast,
  title={Fast r-cnn},
  author={Girshick, Ross},
  booktitle={Proceedings of the IEEE international conference on computer vision},
  pages={1440--1448},
  year={2015}
}



\end{document}